\PassOptionsToPackage{table}{xcolor}
\documentclass[cameraready]{ieeeconf}
\usepackage[T1]{fontenc}
\usepackage{amsmath,amssymb,booktabs,graphicx,tabularx,microtype,tikz,url}
\usepackage{placeins,needspace}
\usetikzlibrary{arrows.meta,calc,positioning}
\definecolor{inkblue}{HTML}{365F9E}
\definecolor{inkcoral}{HTML}{CE4D48}
\definecolor{highlight}{HTML}{EDF3FF}
\definecolor{ruleblue}{HTML}{233F70}
\newcommand{\tableformat}{\centering\footnotesize\setlength{\tabcolsep}{3.0pt}\renewcommand{\arraystretch}{1.08}}
\newcommand{\ours}{\rowcolor{highlight}}
\ifdefined\pdfsuppressptexinfo\pdfsuppressptexinfo=15\relax\fi

\title{SiteScribe: Compile Once, Segment on Every Visit}
\usepackage{capt-of}
\addauthor{David Yan}{1}
\addaffiliation{1}{}{Southeast University}

\newenvironment{evidence}{%
  \par\medskip\noindent\begin{minipage}{\linewidth}
  \tableformat\setlength{\tabcolsep}{2.2pt}%
}{\end{minipage}\par\medskip}
\begin{document}
\pagestyle{plain}

\maketitle
\thispagestyle{plain}
\begin{abstract}
When a robot revisits a room, earlier masks can teach it to recognize familiar categories on surfaces that no earlier view captured. \textbf{SiteScribe} compiles automatically named regions from ten unlabeled views into a fixed-size visual head and an editable vocabulary. A classifier distinguishes competing names while a text regressor shares evidence across them. We fold both mappings into one head that preserves their combined scores even for names added later. Across 39 3RScan sites, the head beats retrieval of the four closest patches per name by 3.44 mIoU points outside all enrollment views, using identical TIPSv2 patches and labels. For classes present in both regions, the lead more than doubles from 1.60 points at depth matches to 3.48 outside. SiteScribe segments each return frame in 20.03 ms without teacher calls or model updates.
\end{abstract}
\section{Introduction}
\begin{figure}[t]
\centering
\includegraphics[width=\linewidth]{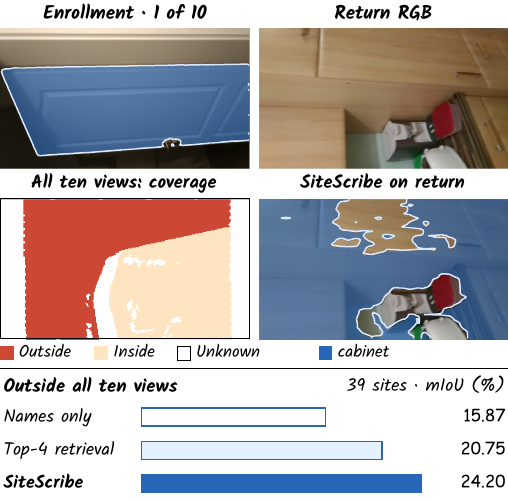}
\caption{Recognizing \emph{cabinet} across visits to a 3RScan site. Blue marks a teacher mask and a return prediction by the matched head for the same category, possibly on different cabinets. Red marks points outside all ten enrollment views. Bars show mean mIoU there across 39 sites. We compute the 3.44-point gain over retrieval before rounding.}
\label{fig:memory}
\end{figure}

A robot looking through a doorway sees the front of a cabinet. The next time it enters the room, the side panel comes into view. A new viewpoint or layout can reveal surfaces missing from every earlier image~\cite{halber2019rescan,wald2019rio}. Reprojection cannot carry a label from the cabinet front to the newly visible side (Fig.~\ref{fig:memory}).

\suppressfloats[t]

\emph{A mask records both where a category appears and what it looks like at the site.} The cabinet front can teach the robot to recognize cabinetry elsewhere in the room. The challenge is to retain that knowledge across visits as the visible surfaces change.

\emph{What to retain.} Maps and scene graphs link labels to locations~\cite{huang2023vlmaps,mccormac2017semanticfusion,gu2024conceptgraphs,werby2024hovsg}. A list of discovered names~\cite{conti2026vocabfree} tells an open-vocabulary segmenter what to look for~\cite{radford2021clip,hajimiri2024naclip,lan2024proxyclip}. To retain local appearance, visual prompts~\cite{wang2023seggpt,zhang2023persam,qi2026dcsam} and feature caches~\cite{zhang2022tip} keep examples. Test-Time Prototype Adaptation~\cite{wang2026tpa} summarizes confident patches in a fixed bank of class prototypes.

\emph{When to learn.} Retrieve and Segment~\cite{aravanis2026rns} fits a classifier for each query image. Robots can adapt during deployment~\cite{blum2022improving,frey2022continual}, and video systems can distill or fuse predictions online~\cite{mullapudi2019online,kim2026ditta}. NEMO~\cite{antonazzi2026nemo} retrieves LoRA experts per frame and merges them over time. Repeated visits let us learn one visual mapping for a site before the robot returns.

\begin{figure*}[t]
\centering
\includegraphics[width=.95\linewidth]{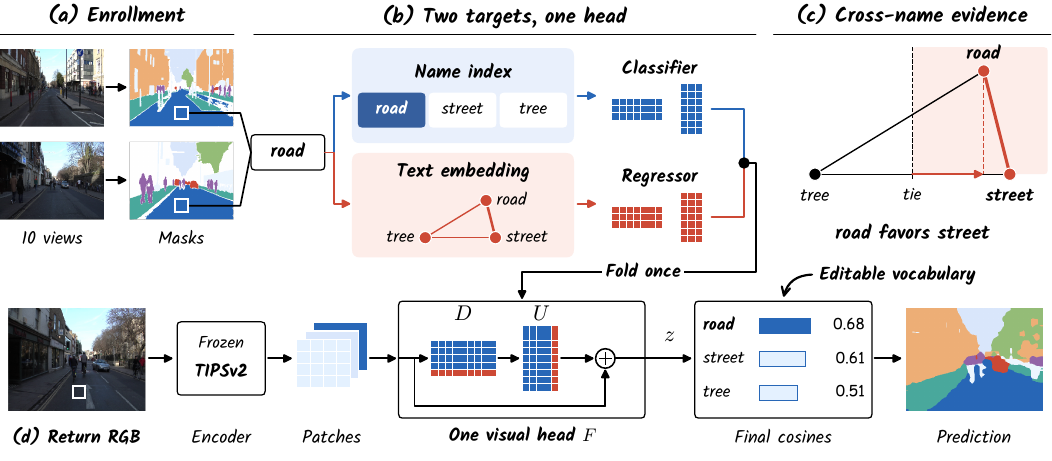}
\caption{How a training name influences two other scores. (a) Two enrollment patches share the label \emph{road}. (b) Blue and coral trace classification and text regression into the folded head. (c) The dashed black line marks equal support for \emph{tree} and \emph{street}. On the marked return patch, evidence from \emph{road} favors \emph{street}. (d) After both fits are combined and normalized, \emph{road} wins. We show three final cosines.}
\label{fig:framework}
\end{figure*}

We call this process \emph{site compilation} (Fig.~\ref{fig:framework}). From ten unlabeled views, a vision-language model proposes names~\cite{ulger2025autovocab,reichard2025vocabfree} and a segmenter outlines regions~\cite{carion2025sam3}. \textbf{SiteScribe} compiles these named masks~\cite{shin2023namedmask,zhou2022maskclip} into a head that transforms each return patch once. All names in the editable vocabulary score the same representation.

A teacher may call the same piece of furniture a \emph{desk} in one view and a \emph{table} in another. Grouping patches by name splits the evidence, while merging the names loses a useful distinction in rooms with both. SiteScribe keeps the names distinct at prediction time and lets a patch labeled \emph{desk} also support \emph{table} through their text embeddings.

Surfaces outside every enrollment view give a direct test of what the head learns from earlier masks (Fig.~\ref{fig:memory}). Given identical TIPSv2 patches and labels, the head beats top-four retrieval there at 36 of 39 3RScan sites. Both methods segment a single RGB image. Geometry identifies these surfaces only for evaluation.

We make three contributions:
\begin{itemize}
\item We introduce \textbf{site compilation} and show that folding two independently fitted mappings into one fixed-size head preserves their combined scores for any subsequent vocabulary.
\item We develop \textbf{dual-target distillation} to separate competition among names from evidence sharing. We derive each name's contribution to the regression margin and show that removing cross-name evidence costs more outside the enrollment views.
\item We introduce a \textbf{visibility-partitioned evaluation} of transfer to unseen surfaces. For the same classes on 3RScan, learning gains 1.88 mIoU points more over retrieval outside all views than at depth matches.
\end{itemize}
\section{Site Compilation}
SiteScribe separates what a patch looks like at the site from the names a robot can assign to it. We fit two mappings at enrollment and fold them into one visual head $F$. On return, the head transforms a frozen patch feature $x$ once. Every row $(q_c,b_c)$ in the editable vocabulary $\mathcal L$ reads the same result:
\begin{equation}
 z=F(x)/\|F(x)\|_2,\qquad \ell_c(z)=q_c^\top z+b_c .
\end{equation}
Each row starts with a unit text vector $q_c=t_c$ and bias $b_c=0$. After bilinear interpolation of the scores, the highest-scoring name labels each pixel.

\subsection{Associating Appearances Across Views}
Two regions can show different surfaces of one desk or different desks of the same category. Spatial maps~\cite{peng2023openscene,kerr2023lerf,deng2026ovimap} support supervision through geometric consistency~\cite{chaplot2021seal,frey2022continual}, and ACE~\cite{brachmann2023ace} learns a scene-specific head from posed views for relocalization. We use teacher-assigned names as noisy class labels to link pixels across images~\cite{wang2021crossimage}, requiring neither poses nor instance matches.

A teacher proposes names for each image and assigns a confidence score to each mask. Masks from different prompts can overlap~\cite{chen2026cocosam}. We assign each covered patch to its highest-scoring mask. A frozen encoder maps image patches and text to a common space. Each covered feature $x_j$ inherits a name index $y_j$ and the corresponding text vector $t_{y_j}$. We write $u_j=x_j/\|x_j\|_2$. Training uses the union $V$ of discovered names. The deployment list retains the most frequently proposed names across views. This separation preserves the supervision and text relations provided by rare names while keeping the deployment vocabulary compact.

For regression, patches with the same name share a text target. Their outer products~\cite{schlag2021fast} can therefore be accumulated across views without matching pixels:
\begin{equation}
 C=\sum_j u_jt_{y_j}^\top=\sum_{a\in V}s_at_a^\top,
 \qquad s_a=\sum_{j:y_j=a}u_j .
 \label{eq:pool}
\end{equation}
The sum $s_a$ records the visual evidence for name $a$. A patch can thus contribute to the same sum as another patch even when their views do not overlap.

\subsection{Dual-Target Distillation Across Names}
Related names can require distinct predictions despite shared visual evidence. In Fig.~\ref{fig:framework}, \emph{road} and \emph{street} have separate output rows but nearby text embeddings~\cite{li2022lseg}. Unlike methods that filter ambiguous names~\cite{chen2025freecp} or retrieve class references~\cite{xuan2025reme}, dual-target distillation gives each patch an index target to distinguish competing names and a text target to share visual evidence through embedding proximity.

The index specifies which label should win. A low-rank residual classifier $G$~\cite{gao2021clipadapter,hu2022lora} maximizes the log probability of $y_j$ using scaled cosine scores between $G(x_j)$ and the text vectors in $V$. In parallel, reduced-rank ridge regression fits a map $W$ from $u_j$ to $t_{y_j}$~\cite{mukherjee2011rrr,bertinetto2019r2d2}.

\emph{Additive site statistics.} With fixed features and targets, two $d\times d$ matrices suffice to fit the regressor from $m$ patches: $C$ in Eq.~\ref{eq:pool} and $H=\sum_j u_ju_j^\top+(m/d)I$. Each view adds to both matrices without increasing their size. The classifier learns from individual patches.

A training name can tip the balance between two other names. To see how, let $P$ be an orthonormal basis for the retained text subspace. Substituting Eq.~\ref{eq:pool} into the ridge solution $W=H^{-1}CPP^\top$ separates visual evidence $h_a(x)$ from the relation $R_a(q)$ between training name $a$ and any vocabulary vector $q$.
\begin{equation}
 q^\top W^\top x=\sum_{a\in V}\underbrace{x^\top H^{-1}s_a}_{h_a(x)}
 \underbrace{(P^\top t_a)^\top(P^\top q)}_{R_a(q)} .
 \label{eq:transfer}
\end{equation}
Every patch labeled $a$ contributes to $h_a(x)$ with signed weight $x^\top H^{-1}u_j$. For two competing names $c$ and $r$, the contribution of $a$ to their regression margin is
\[
 \delta_{a\to(c,r)}(x)=h_a(x)\big[R_a(q_c)-R_a(q_r)\big].
\]
Positive values favor $c$, negative values favor $r$, and equal projected relations cancel. The sign of the visual evidence can therefore reverse a preference suggested by text alone.

On the marked patch in Fig.~\ref{fig:framework}, \emph{road} favors \emph{street} over \emph{tree}, although \emph{road} wins overall. Two names with identical projections onto $P$ receive equal regression contributions. The classifier can still separate them.

\subsection{Compiling a Visual Head for Editable Readout}
Every query $q$ in Eq.~\ref{eq:transfer} scores the same $W^\top x$. For a name $c\notin V$, the sum has no term with $a=c$. Its entire regression score therefore comes from other names. A new row can draw on the site's visual evidence without retrieving a single enrollment patch.

We train $G$ with cross-entropy and independently solve for $W$ in closed form. Because both maps are affine, we can fold their weighted sum into one residual head before normalization~\cite{ding2021repvgg,peftcat}.
\begin{equation}
 \begin{aligned}
 F(x)&=0.8\,G(x)+0.2\,(x+4W^\top x)\\
     &=x+UDx+b,\quad \operatorname{rank}(UD)\leq160 .
 \end{aligned}
 \label{eq:fold}
\end{equation}
We stack the input projections in $D$ and concatenate the scaled output projections in $U$ (Fig.~\ref{fig:framework}). The two fits have widths at most 128 and 32. The bias $b$ combines their offsets.

\textbf{Proposition 1 (Vocabulary-independent folding).} For $F(x)\ne0$, folding preserves every score for any vocabulary chosen before or after compilation. Indeed, Eq.~\ref{eq:fold} preserves $F(x)$ and hence $z$, so both forms give the same $q_c^\top z+b_c$ for every row. Each $\delta_{a\to(c,r)}$ enters the final margin with factor $0.8/\|F(x)\|_2$.

At width $w$, the head stores $2dw+w+d$ scalars regardless of the number $N$ of training patches. Each new name adds $d+1$ scalars to the vocabulary. Scoring $K$ names costs $O(dw+dK)$ per patch. Exhaustive retrieval spends $O(dN)$ on key comparisons.

\subsection{Controlled Vocabulary Expansion}
\emph{Editing the vocabulary changes the competition.} With $F$ fixed, each untouched row keeps its score. An added row can still displace the winner. A new name must win on its own examples~\cite{liu2025ppcn,ma2026hera} while limiting such displacements~\cite{sun2026tbl}. To balance underprediction~\cite{yan2026textalone} and inflated scores~\cite{wu2019large}, we average each new text vector with a prototype from two teacher-labeled views and calibrate its bias~\cite{chao2016gzsl}.

New names can displace disjoint sets of old predictions. We therefore share a \emph{displacement budget} $\rho=1\%$ across $J$ proposals. The \emph{trusted patches} $\mathcal H$ are those outside the prototype views where the old winner agrees with the teacher. Let $D_c$ contain the trusted patches where $q_c^\top z+b_c>\max_{i\in\mathcal L}\ell_i(z)$. With ties favoring old rows, the union of these sets contains exactly the trusted patches that change winners. Calibrating each bias to allow at most $\lfloor\rho|\mathcal H|/J\rfloor$ such wins gives
\begin{equation}
 \left|\bigcup_{c=1}^J D_c\right|\leq\sum_{c=1}^J|D_c|
 \leq J\left\lfloor\frac{\rho|\mathcal H|}{J}\right\rfloor\leq\rho|\mathcal H| .
 \label{eq:joint}
\end{equation}
We admit $c$ only if $\mathcal H\ne\varnothing$ and $c$ wins on a separate patch labeled $c$. The head and old rows stay fixed.
\section{Experiments}
We enroll a site from ten unlabeled RGB views. By default, Qwen2.5-VL-7B~\cite{bai2025qwen} proposes names, SAM~3~\cite{carion2025sam3} supplies masks and TIPSv2-B/14~\cite{cao2026tipsv2} encodes a $32\times32$ grid of patches.

ScanNet~\cite{dai2017scannet} tests cross-scan reuse in two development groups (A and B, ten rooms each) and 30 held-out rooms (C). For 39 sites in 3RScan~\cite{wald2019rio}, we reuse one head per site across 90 rescans totaling 9,000 frames. CamVid~\cite{brostow2008camvid} tests reuse on later frames of four road videos.

An independent text encoder maps discovered names to benchmark classes. Unmatched predictions count as errors. We pool counts per scan or road block for mean IoU over present classes (mIoU, \%). We weight rooms, sites or videos equally and bootstrap paired differences before rounding (95\% intervals).

\subsection{What to Retain Between Visits}
\label{sec:memory}
Local appearance adds information beyond the list of names. With the encoder and names fixed, learning from local masks raises mIoU from 24.76 to 54.34 on ScanNet C, improving all 30 rooms. Even at equal patch counts per training name, ten local views beat ten views from other rooms by 6.11 points [2.37, 10.93] on A.

We give the \emph{matched} head, caches and two adapted classifiers identical patches and labels (Table~\ref{tab:budget}). The default head also learns from names outside the deployment list.

\begin{table}[!ht]
\tableformat
\caption{What to retain at a site. All rows share the output vocabulary. We adapt Tip-Adapter and Gaussian discriminant analysis (GDA) to patches. The RNS-style fit~\cite{aravanis2026rns} uses teacher masks.}
\label{tab:budget}
\begin{tabularx}{\linewidth}{@{}Xrrrr@{}}
\toprule
Representation & A$\uparrow$ & B$\uparrow$ & 3RScan$\uparrow$ & CamVid$\uparrow$\\
\midrule
Names alone & 21.00 & 24.91 & 16.15 & 13.15\\
View prototypes & 48.23 & 45.38 & 22.24 & 38.90\\
RNS-style fit & 42.08 & 41.03 & 18.18 & 36.91\\
Nearest patch & 50.40 & 46.31 & 22.66 & 43.10\\
Top-4 patches per name & 50.92 & 46.82 & 22.86 & 44.46\\
Tip-Adapter-style~\cite{zhang2022tip} & 46.83 & 46.85 & 20.88 & 42.12\\
GDA-style~\cite{wang2024gda} & 49.20 & 47.56 & 21.06 & 45.24\\
\midrule
SiteScribe, matched & 52.73 & \textbf{50.75} & 25.32 & \textbf{45.35}\\
\ours SiteScribe, default & \textbf{52.79} & \textbf{50.75} & \textbf{25.45} & 45.26\\
\bottomrule
\end{tabularx}
\end{table}

With TIPSv2, the matched head beats top-four retrieval in all four groups, gaining 2.46 points [1.83, 3.07] on 3RScan. In 72 ScanNet rooms disjoint from A, B and C, it beats an oracle that uses return labels to select the best of four retrieval rules per room. The gain is 1.93 points with 7B names and 1.03 with Qwen3.8-27B names.

On A and 3RScan, dense SigLIP~\cite{zhai2023siglip} also favors the head over top-four retrieval, while standard CLIP ViT-B/16 favors retrieval.

\emph{What additional views contribute.} Under a 1.25 MiB limit per room on ScanNet A, we rebuild the vocabulary as we add views. The matched head gains 9.22 mIoU points from five views to ten, then just 0.87 from ten to forty.

Even with the same patches, learning across views matters. We split patches between two fits, either by view or equally within each view. Mixing views improves their mean score in 18 of 20 development rooms and all four videos.

\begin{figure*}[!t]
\centering
\includegraphics[width=.95\textwidth]{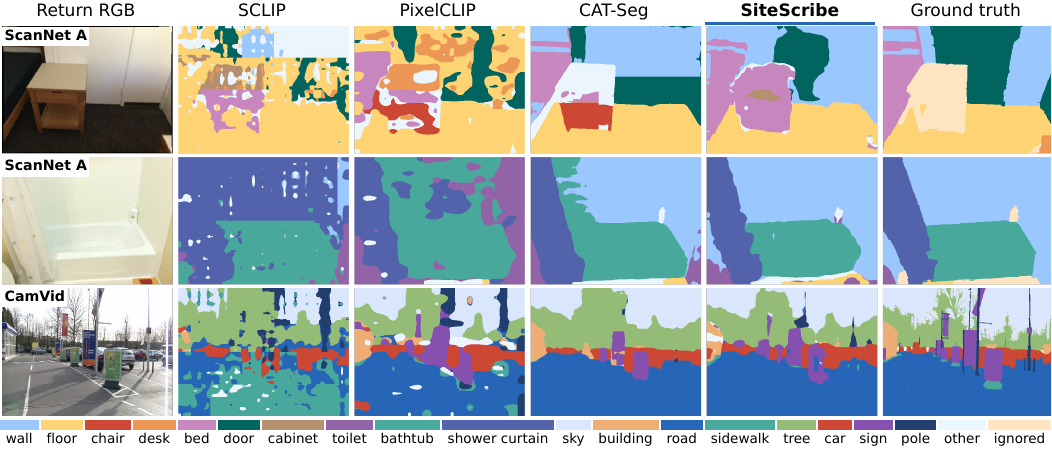}
\caption{Four segmenters share the site vocabulary. Examples show a bedroom door, a shower curtain and a car. Pale apricot marks ignored pixels.}
\label{fig:methods}
\end{figure*}

\subsection{Where Earlier Masks Help on Return}
Reprojection transfers labels by location, but a depth match provides a vote only if it carries a mask label in the deployment list. Such votes cover 23.85\% of evaluable points on average across 3RScan sites. Where they exist, reprojection leads the matched head (32.43 vs.\ 29.87 mIoU).

Outside every enrollment view, a mask can still teach the robot what a category looks like. Learning from its patches beats retrieving them by 3.44 points [2.48, 4.49] in this region (Table~\ref{tab:geometry}).

\begin{table}[htb]
\tableformat
\caption{3RScan mIoU by visibility. Depth matches (5\% tolerance) include points without votes. Outside denotes points beyond the RGB and depth fields of all enrollment views. The upper block scores classes present in each region. The lower block uses only classes present in both regions of each rescan.}
\label{tab:geometry}
\setlength{\tabcolsep}{2.9pt}
\begin{tabularx}{\linewidth}{@{}Xrrr@{}}
\toprule
& & \multicolumn{2}{c}{No depth match}\\
\cmidrule(l){3-4}
Readout & Depth match & All & Outside\\
\midrule
Names alone & 16.53 & 16.64 & 15.87\\
Top-4 retrieval & 26.16 & 21.89 & 20.75\\
\midrule
Index only & 26.19 & 24.41 & 23.82\\
Text only & 27.53 & 24.29 & 23.46\\
Same-name terms only & 26.51 & 22.54 & 21.55\\
\ours SiteScribe, matched & \textbf{27.65} & \textbf{25.00} & \textbf{24.20}\\
\midrule
Common-class gain & Depth match & Outside & Difference\\
Matched head over Top-4 & $+1.60$ & $+3.48$ & $\mathbf{+1.88}$\\
\bottomrule
\end{tabularx}
\end{table}

The head's lead more than doubles when we compare the same classes. Counting a class such as \emph{cabinet} only when it appears in both regions of a rescan, we find a gain over retrieval of 1.60 points at depth matches and 3.48 outside. The difference averages 1.88 points [0.79, 3.00] and is positive at 29 of 39 sites.

Across all six feature readouts, the mean head-minus-retrieval difference is larger outside. Even with standard CLIP, retrieval's lead shrinks there. For TIPSv2, the head also gains more in mean class accuracy outside after matching nearest-patch similarity within each class.

\subsection{How Names Share Visual Evidence}
Classification alone accounts for much of the advantage outside all views. It beats top-four retrieval by 3.06 points [1.91, 4.30]. The matched head adds 0.38 [$-0.26$, 1.01] (Table~\ref{tab:geometry}).

\emph{What the fitted head uses.} To isolate evidence from other names, we remove their terms in Eq.~\ref{eq:transfer} while fixing the classifier, same-name terms and normalization. For classes present in both regions, removal costs 1.38 points [0.60, 2.20] more outside than at depth matches. Dropping the entire regression branch and normalizing the classifier alone costs 0.89 points [0.37, 1.49] less outside. The head thus relies more on other names precisely where a standalone classifier comes closer to matching it.
\begin{table}[htb]
\tableformat
\caption{Distillation with the same features and output names. The last three rows match total width. KL adds the frozen readout's soft targets to the index loss while retaining text regression.}
\label{tab:ablation}
\begin{tabularx}{\linewidth}{@{}Xrrrrr@{}}
\toprule
Training targets & A$\uparrow$ & B$\uparrow$ & C$\uparrow$ & 3RScan$\uparrow$ & CamVid$\uparrow$\\
\midrule
None (frozen) & 21.00 & 24.91 & 24.76 & 16.15 & 13.15\\
Index only & 51.22 & 49.82 & 53.60 & 24.45 & 43.39\\
Text only & 51.96 & 49.81 & 53.69 & 24.99 & 43.54\\
\midrule
Two classifiers & 51.21 & 49.94 & 53.81 & 24.57 & 43.43\\
Index + KL + text & 52.69 & 50.50 & \textbf{54.78} & \textbf{26.62} & 43.13\\
\ours Index + text (ours) & \textbf{52.79} & \textbf{50.75} & 54.34 & 25.45 & \textbf{45.26}\\
\bottomrule
\end{tabularx}
\end{table}

\emph{Why fit two mappings.} At fixed total width, a text regressor gives higher mean mIoU than a second classifier in all five groups (Table~\ref{tab:ablation}). The same two targets can also train a single head. On identical 3RScan patches and names, separate fits beat a width-160 head trained with cross-entropy and cosine loss by 1.23 points [0.75, 1.73].

With either naming model, the matched head beats both individual branches on average across the 72 additional rooms. The benefit of softer targets varies by scene. Adding KL favors ScanNet C and 3RScan, while the two original targets lead on A, B and CamVid. Under matched 7B supervision, text and visual prototypes improve 3RScan by 1.06 points but cost 0.34 across the 72 rooms.

\emph{Which errors persist after compilation.} In ScanNet B, we randomly select 30\% of patches bearing deployment names and assign each source name a fixed substitute. Classification loses 6.81 points. Losses still exceed six points with label smoothing or a second classifier, but fall to 0.72 with text regression alone and 0.04 with the matched head.

\subsection{What Compilation Saves on Return}
Trident calls SAM to refine each return frame. SiteScribe uses SAM~3 only to label the enrollment views. On return, the robot encodes a single RGB frame and applies the stored head and vocabulary (Table~\ref{tab:systems}).

\begin{table}[htb]
\tableformat
\caption{Single-frame segmentation with the same site vocabulary. The lower block also learns from enrollment masks. We score all frames and time the same subset in milliseconds per frame.}
\label{tab:systems}
\setlength{\tabcolsep}{1.6pt}
\begin{tabularx}{\linewidth}{@{}Xrrrrrr@{}}
\toprule
& \multicolumn{2}{c}{ScanNet A} & \multicolumn{2}{c}{3RScan} & \multicolumn{2}{c}{CamVid}\\
\cmidrule(lr){2-3}\cmidrule(lr){4-5}\cmidrule(l){6-7}
Method & mIoU$\uparrow$ & ms$\downarrow$ & mIoU$\uparrow$ & ms$\downarrow$ & mIoU$\uparrow$ & ms$\downarrow$\\
\midrule
SCLIP~\cite{wang2024sclip} & 24.76 & 89.56 & 12.42 & 52.20 & 25.73 & 85.98\\
PixelCLIP~\cite{shin2024pixelclip} & 25.07 & 45.04 & 13.92 & 16.17 & 32.18 & 26.48\\
ProxyCLIP~\cite{lan2024proxyclip} & 31.76 & 49.35 & 17.18 & 130.51 & 32.89 & 32.89\\
Trident~\cite{shi2025trident} & 32.58 & 200.17 & 15.94 & 121.45 & 34.06 & 84.84\\
CAT-Seg~\cite{cho2024catseg} & 48.68 & 175.74 & 20.89 & 150.84 & \textbf{50.67} & 122.30\\
\midrule
CAT-Seg, tuned head & 47.81 & 180.20 & 19.87 & 140.34 & 49.84 & 145.05\\
CAT-Seg CLIP + our head & 47.79 & 62.52 & 20.57 & \textbf{14.39} & 43.77 & 61.38\\
\ours SiteScribe & \textbf{52.79} & \textbf{30.79} & \textbf{25.45} & 20.03 & 45.26 & \textbf{21.34}\\
\bottomrule
\end{tabularx}
\end{table}

SiteScribe uses under one fifth of CAT-Seg's frame time on all three datasets in Table~\ref{tab:systems}. It leads on ScanNet A and gains 4.56 mIoU points [2.78, 6.45] on 3RScan. CAT-Seg leads on B and all four CamVid videos (Fig.~\ref{fig:methods}).

\subsection{Reusing the Compiled Predictor}
\begin{figure}[!ht]
\centering
\includegraphics[width=.97\linewidth]{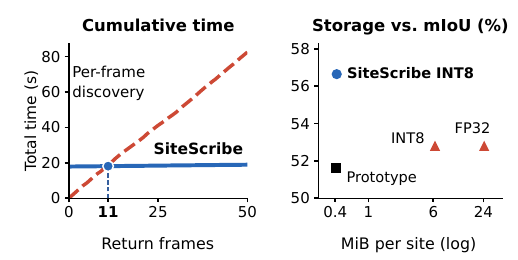}
\caption{The blue dot marks the crossover at frame 11. Sizes include vocabulary and metadata. Triangles denote full patch caches.}
\label{fig:cost}
\end{figure}

Across three ScanNet B rooms, SiteScribe's mean total time including setup stays below per-frame discovery from frame 11 through 50 (Fig.~\ref{fig:cost}). Shorter SAM~3 prompt lists trade accuracy for speed (Table~\ref{tab:cost}).

\begin{table}[!ht]
\tableformat
\caption{Three B rooms, 50 frames each. Frame time includes encoding and prediction. Top-$K$ selects cached SAM~3 prompts by patch similarity.}
\label{tab:cost}
\begin{tabularx}{\linewidth}{@{}Xrrr@{}}
\toprule
System & Setup (s)$\downarrow$ & Frame (ms)$\downarrow$ & mIoU$\uparrow$\\
\midrule
Per-frame Qwen + SAM 3 & \textbf{0} & 1,649.19 & 46.56\\
Top-4 + SAM 3 & 11.42 & 213.60 & 14.18\\
Top-8 + SAM 3 & 11.42 & 342.56 & 23.68\\
Top-16 + SAM 3 & 11.42 & 595.67 & 35.07\\
\ours SiteScribe & 17.90 & \textbf{20.72} & \textbf{56.66}\\
\bottomrule
\end{tabularx}
\end{table}

At similar file sizes, the 8-bit quantized head beats FP32 view prototypes by 5.01 points in these rooms. On 3RScan the FP32 head occupies at most 0.95 MiB per site.

\subsection{Editing the Vocabulary}
\emph{Where a new name gets its evidence.} We exclude two names from both fits and restore their text rows. With the head fixed, we permute the relations $R_a(q)$ across training names in Eq.~\ref{eq:transfer}. The original pairing yields higher IoU for the restored rows in 10 of 17 eligible rooms and all four videos. Only pixels won by those rows receive credit.

\emph{How new names affect old predictions.} We now withhold two word families while allowing other names for the same classes in training. Restoring one name per family with a visual prototype under the joint budget raises target IoU by 34.92 points [23.35, 46.28], averaging first over target classes and then over the 17 rooms where they appear on return.

\begin{table}[htb]
\tableformat
\caption{Two names proposed per unit (20 rooms, 11 road blocks). The 1\% cap applies jointly to trusted enrollment patches.}
\label{tab:extend}
\begin{tabularx}{\linewidth}{@{}Xrrrrr@{}}
\toprule
Budget & Cap satisfied$\uparrow$ & Admitted & A$\uparrow$ & B$\uparrow$ & CamVid$\uparrow$\\
\midrule
No cap & 0/31 & 62/62 & 48.53 & 45.35 & 38.17\\
1\% per row & 1/31 & 61/62 & \textbf{51.19} & \textbf{49.09} & 43.10\\
\ours 1\% joint (ours) & \textbf{31/31} & 60/62 & 50.82 & 48.69 & \textbf{43.93}\\
\bottomrule
\end{tabularx}
\end{table}

The joint cap holds at enrollment in all 31 units (Eq.~\ref{eq:joint}, Table~\ref{tab:extend}). On A, it cuts the share of valid return pixels switching from correct to incorrect from 1.40\% to 0.99\%. This share exceeds 1\% in 17 of 31 units, peaking at 9.28\%.
\section{Conclusion}
A robot that has seen only the front of a cabinet may later need to recognize its side. SiteScribe retains what the robot learned about local appearance in a fixed-size visual mapping. The robot can discard the training patches and still query that mapping with new names.

On 3RScan, learning and retrieval start from identical patches. For classes visible in both regions, the advantage of learning more than doubles from 1.60 mIoU points at depth matches to 3.48 outside all enrollment views. A mask can teach the robot to recognize a category well beyond the surface it labels.
\FloatBarrier
\section*{Acknowledgment}
OpenAI Codex assisted with drafting and revising the manuscript and appendix, writing experimental and evaluation code, preparing tables and figure scripts, and checking reported results against experiment records.
\needspace{18\baselineskip}
\appendix
\raggedbottom
\setcounter{table}{0}
\setcounter{figure}{0}
\renewcommand{\thetable}{S\arabic{table}}
\renewcommand{\thefigure}{S\arabic{figure}}
\renewcommand{\theHtable}{S\arabic{table}}
\renewcommand{\theHfigure}{S\arabic{figure}}
\noindent\textbf{Guide to the evidence}\par
\begin{evidence}
\begin{tabularx}{\linewidth}{@{}lXr@{}}
\toprule
Section & Research question & Page\\
\midrule
\ref{sec:data} & Which visits and classes count? & \pageref{sec:data}\\
\ref{sec:fit} & What survives folding? & \pageref{sec:fit}\\
\ref{sec:retrieval} & When does learning beat retrieval? & \pageref{sec:retrieval}\\
\ref{sec:geometry} & What transfers to unseen surfaces? & \pageref{sec:geometry}\\
\ref{sec:systems} & How do complete systems compare? & \pageref{sec:systems}\\
\ref{sec:targets} & How do views, storage and targets matter? & \pageref{sec:targets}\\
\ref{sec:edits} & How do new names affect old predictions? & \pageref{sec:edits}\\
\ref{sec:cost} & When does enrollment pay off? & \pageref{sec:cost}\\
\ref{sec:stress} & Which label errors persist on return? & \pageref{sec:stress}\\
\bottomrule
\end{tabularx}
\end{evidence}

\section{Data and evaluation units}
\label{sec:data}
\subsection{Enrollment and return images}
\textbf{ScanNet.} We group ScanNet v2 train and validation scans by physical space. The first two scan suffixes supply enrollment and return images, respectively. We used group A and CamVid during model selection. After excluding previously examined sites and acquisition attempts, we ordered the remaining eligible sites by a fixed hash, taking ten rooms for B and the next 30 for C. The primary recipe was fixed before scoring B. Its two-classifier and shuffled-target controls were added later. C shares no rooms with A or B. We checked all 3,300 images in C for duplicate hashes within and across groups and saved predictions before decoding return labels.

We start with a uniform time grid, using frame indices when timestamps are unreliable. We discard adjacent near duplicates if translation is below 5 cm and rotation below 5 degrees, filling gaps with the farthest eligible time index. Of 50 enrollment candidates we take indices $0,6,12,18,25,31,37,40,43,49$, counting from zero. Each return scan contributes 100 frames. In five C scans (0415, 0526, 0048, 0079 and 0373), greedy sampling stopped early. A fallback specified before inference selects 100 increasing labeled frame indices with finite poses by dynamic programming, minimizing squared deviation from uniform spacing under the same adjacent-pose thresholds.

\textbf{3RScan.} Of 110 validation pairs from 47 references, 20 rescans lack 100 RGB frames with pose files. We fit once on ten equally spaced images from each of the remaining 39 references and reuse the head on every eligible rescan. Each rescan supplies 100 evenly spaced images among frames with finite poses and rotation determinants within 0.01 of one. The 90 rescans supply 9,000 evaluation frames disjoint from enrollment. The scan identifiers establish distinct recordings but do not establish elapsed time.

We ray-cast the annotated v2 mesh into each $960\times540$ RGB view. A triangle takes the majority NYU40 vertex label, breaking ties by the smallest ID. We use the nearest hit and ignore misses and labels outside IDs 1--12, 14, 16, 24, 28, 33, 34, 36 and 39. At $224\times172$ we compare rendered depth with sensor depth wherever both exist, allowing 5\% relative error. All 90 pairs pass the 50\% median frame agreement threshold (minimum 84.8\%, median 96.3\%). Geometry supports selection and evaluation. The predictor takes RGB alone.

\textbf{CamVid.} Eleven road blocks from four videos each contain 15 enrollment candidates, a five-frame gap and 30 later frames. We use indices $0,1,2,4,6,7,8,10,12,14$. These windows test short-term reuse within a video.

\subsection{Scoring and uncertainty}
A separate CLIP ViT-L/14 text encoder matches discovered names to benchmark classes at cosine threshold 0.75. Unmatched predictions count as errors on valid pixels. Benchmark names in direct-query comparisons require no matching. We pool intersections and unions over a scan or block, then average IoU over present classes. We average rescans within each reference and blocks within each video before giving independent units equal weight.

Segmentation scores are mIoU (\%) unless specified. We compute differences before rounding. Unless a comparison specifies otherwise, paired 95\% intervals use 2,000 percentile bootstrap draws over rooms, reference sites or source videos with seed 2026. With four videos the minimum exact two-sided sign-flip probability is 0.125.

\section{Fitting and folding the predictor}
\label{sec:fit}
\subsection{Supervision from ten images}
We run Qwen2.5-VL-7B-Instruct locally with greedy decoding, a $768^2$ pixel budget and at most 256 generated tokens. The exact instruction is:
\begin{quote}\small
List every object category visible in this image that could be segmented as a distinct region (both things and stuff). Rules: output a JSON array of short lowercase singular English noun phrases; use the most common canonical name (e.g. ``tv'' rather than ``television''); no attributes, no counts, no proper nouns; at most 20 entries. Output JSON array only.
\end{quote}
We lowercase and trim strings, retaining the first 20 distinct parsed names. One unparseable response in B and two empty responses in C remain in the budget. Training uses the union of names. Deployment keeps up to 64 indoor or 27 road names by number of proposing views with alphabetical ties.

SAM~3 receives the names proposed on each image. We retain up to ten masks per name at threshold 0.5. The highest score rounded to four decimals wins overlaps, with ties going to the highest vocabulary index. Nearest-neighbor sampling transfers labels to the $32\times32$ grid. Uncovered patches supply no loss. We average eight unit text embeddings per name and normalize again. The prompts describe a photo of a, the, a small, a large or one instance of the concept, or a cropped, bright or close-up photo.

\subsection{Two objectives on one set of features}
Let $u_j=x_j/\|x_j\|_2$ and let $y_j$ be the teacher's name index for patch $j$. The width-128 residual classifier $G(x)=x+U_gD_gx+b_g$ uses two affine projections. With frozen logit scale $\tau$ and unit text vectors $t_c$, we minimize
\[
 -\frac1m\sum_{j=1}^m\log\frac{\exp s_{y_j}(G(x_j))}{\sum_{c\in V}\exp s_c(G(x_j))},
 \quad s_c(v)=\tau\frac{t_c^\top v}{\|v\|_2}.
\]
The second projection starts at zero. Full-batch AdamW uses initial learning rate $10^{-3}$, weight decay $10^{-4}$ and cosine decay with period 80 steps. We take the final update at step 80 indoors and step 40 on roads with seed zero. The multiroom fit uses all 100 images at each step.

Stack $u_j^\top$ and $t_{y_j}^\top$ as rows of $X,Y\in\mathbb R^{m\times d}$. With $H=X^\top X+(m/d)I$ and $C=X^\top Y$, completing the square gives
\[
\begin{aligned}
 &\|XW-Y\|_F^2+(m/d)\|W\|_F^2\\
 &\quad=\|H^{1/2}W-H^{-1/2}C\|_F^2+\mathrm{const}.
\end{aligned}
\]
Left multiplication by $H^{1/2}$ preserves rank. Truncation gives $W=H^{-1}CPP^\top$, where $P$ contains the leading right singular vectors of $H^{-1/2}C$ up to rank 32. We solve in a thin QR basis of the text vectors. Given fixed text vectors and a fixed choice at singular-value ties, $H$ and the per-name sums $s_a$ suffice for regression because $C=\sum_a s_at_a^\top$. The classifier still needs individual examples.

For disjoint batches of enrollment patches $B_i$, let $m_i=|B_i|$, $H_i=\sum_{j\in B_i}u_ju_j^\top+(m_i/d)I$ and $C_i=\sum_{j\in B_i}u_jt_{y_j}^\top$. With fixed encodings and assignments, $H=\sum_i H_i$ and $C=\sum_i C_i$ because $\sum_i m_i=m$. These sums determine the same regression solution as a joint fit under the same tie rule. The deployed predictor stores the folded factors and vocabulary.

\subsection{What survives compilation}
Collecting the training names gives $W^\top x=P\sum_{a\in V}h_a(x)P^\top t_a$. This vector is independent of the deployment vocabulary. For an arbitrary output row $q$, the regression contribution before scaling is
\[
 q^\top W^\top x=\sum_{a\in V}\underbrace{x^\top H^{-1}s_a}_{h_a(x)}
 \underbrace{(P^\top t_a)^\top(P^\top q)}_{R_a(q)}.
\]
The regression margin $x^\top W(q_c-q_r)$ vanishes for every $x\in\mathbb R^d$ exactly when $q_c-q_r$ lies in the null space of $W$. In particular, if $P^\top(q_c-q_r)=0$, this term cannot distinguish rows $c$ and $r$ on any patch. The classifier, identity path and biases can still distinguish them. If $c\notin V$, there is no term with source $a=c$ in the sum for $q_c$. In particular, dropping all cross-name terms sets this regression contribution to zero. The remaining paths can still score the row. These statements hold at fixed $H$ and $P$ within a fitted model.

\textbf{Reading Fig.~2.} Panel (c) shows the three text vectors projected into the fitted subspace. Its horizontal axis points from \emph{tree} toward \emph{street}. The black line marks zero inner product with this direction. The projected \emph{road} vector falls on the \emph{street} side, and its visual evidence is positive on the marked CamVid patch. Its contribution to the unscaled regression margin is $20.17(0.967-0.886)\approx 1.63$. Summing over all training names gives $1.64$. The final margin includes the classifier and identity paths and divides by the feature norm. The final cosines are 0.677 for \emph{road}, 0.607 for \emph{street} and 0.507 for \emph{tree}.

Writing $4W^\top=U_aD_a$ and $\alpha=0.8$, the combined feature before normalization is
\[
 x+[\alpha U_g\quad (1-\alpha)U_a]
 \begin{bmatrix}D_g\\D_a\end{bmatrix}x+\alpha b_g.
\]
The brackets give the output and input factors $U$ and $D$ in Fig.~2. For any fixed patch with nonzero output, the normalized feature is therefore identical before and after folding. Taking its dot product with any row and adding that row's bias preserves the score, including for a row chosen after compilation.

Balancing branch root-mean-square magnitudes gave weights from 0.768 to 0.799 over 126 development settings. We fixed 0.8 thereafter. The correction has rank at most 160. The identity path can retain full rank. For inner width $w$, the head stores $2dw+w+d$ scalars. At $d=768,w=160$, this is 246,688 scalars, between 321 and 322 equal-precision keys before labels. Section~\ref{sec:cost} measures actual serialized files separately.

\section{Learning versus patch retrieval}
\label{sec:retrieval}
\textbf{Two ways to use the same supervision.} Retrieval keeps labeled patches as examples. The matched head learns a mapping from those exact patches. We keep this pairing as we change the encoder, feature readout, mask source or naming model. The default head also learns from names outside the deployment list.

\subsection{Matching the training examples}
\textbf{Changing the mask source.} With the same 7B names, Grounding DINO Tiny~\cite{liu2024groundingdino} supplies boxes to SAM~2.1 Hiera Large~\cite{ravi2025sam2}. We threshold detections at 0.25 and apply per-class nonmaximum suppression at IoU 0.60, keeping at most ten boxes per name and 40 per image. At overlaps the largest product of detection confidence and mask quality wins. With these masks the matched head still beats nearest-patch retrieval on A and CamVid (Table~S1). Section~\ref{sec:stress} isolates errors in names and locations while keeping the teacher fixed.

The cache stores all FP32 keys carrying deployed names. For unsupported names we use text cosine. For each supported name, nearest-patch retrieval takes the largest key cosine. Top-four retrieval averages the four largest, using all keys if fewer are available. We upsample the scores before assigning labels. The matched head restricts both fits to these exact names and positions without relabeling overlaps. This removes 544 patches in A, 25 in B, 5,638 in 3RScan and 1,355 in CamVid. On 3RScan the restriction affects 16 sites and leaves 270,576 labeled patches across 39 references.

\begin{evidence}
\captionof{table}{Matched head versus nearest-patch retrieval. Wins count rooms, reference sites or videos. The first block uses the default encoder and teacher.}
\begin{tabular*}{\linewidth}{@{\extracolsep{\fill}}lrrrr@{}}
\toprule
Group & Cache & Head & Gain [95\% CI] & Wins\\
\midrule
\multicolumn{5}{@{}l}{\emph{TIPSv2 with SAM 3}}\\
A & 50.40 & 52.73 & $+2.33$ [0.32, 4.14] & 8/10\\
B & 46.31 & 50.75 & $+4.44$ [2.32, 6.76] & 9/10\\
3RScan & 22.66 & 25.32 & $+2.66$ [2.04, 3.29] & 35/39\\
CamVid & 43.10 & 45.35 & $+2.26$ [1.78, 2.74] & 4/4\\
\midrule
\multicolumn{5}{@{}l}{\emph{TIPSv2 with Grounding DINO Tiny and SAM 2.1}}\\
A & 44.53 & 47.57 & $+3.04$ [1.30, 4.67] & 9/10\\
CamVid & 42.58 & 44.02 & $+1.44$ [0.45, 2.12] & 3/4\\
\midrule
\multicolumn{5}{@{}l}{\emph{SigLIP SO400M/14 with SAM 3}}\\
A & 32.77 & 35.17 & $+2.40$ [0.78, 3.86] & 8/10\\
3RScan & 15.92 & 17.35 & $+1.44$ [0.86, 2.01] & 32/39\\
\midrule
\multicolumn{5}{@{}l}{\emph{CLIP ViT-B/16 with SAM 3}}\\
A & 39.55 & 33.85 & $-5.70$ [$-7.89$, $-3.67$] & 0/10\\
3RScan & 15.63 & 13.96 & $-1.68$ [$-2.36$, $-1.05$] & 7/39\\
\midrule
\multicolumn{5}{@{}l}{\emph{CLIP value path with SAM 3}}\\
A & 40.81 & 38.42 & $-2.39$ [$-4.11$, $-0.78$] & 2/10\\
3RScan & 16.41 & 16.03 & $-0.38$ [$-0.99$, 0.19] & 15/39\\
\bottomrule
\end{tabular*}
\end{evidence}

On 3RScan, the default head scores 25.45, a gain of 2.79 [2.12, 3.46] over nearest-patch retrieval. Under matched supervision, mean class recall rises from 32.14\% to 35.04\% and pixel accuracy from 45.45\% to 50.72\%. The CLIP control changes both encoders and preprocessing, using $512\times512$ input, interpolated positions and the frozen projection to 512 dimensions. The value-path variant uses each token's projected value in the last attention block. Removing the mean direction of the labeled features from both predictors reduces CLIP's retrieval advantage to 2.91 points on A and 0.26 on 3RScan.

\subsection{A common retrieval rule across encoders}
For each name, we average its four highest patch cosines or all available cosines if fewer than four exist. We use text cosine for names without support. We interpolate the resulting scores before taking the maximum. The nearest-patch controls reproduce the archived labels pixel for pixel. For SigLIP SO400M/14 (384 checkpoint) we interpolate positional embeddings for $448\times448$ inputs and apply the native attention pooling head separately to each final token. With one key the attention weight is one, so the value and output projections followed by the residual MLP give a dense 1,152-dimensional readout. Both methods receive these same features and the same frozen text vectors.

\begin{evidence}
\captionof{table}{Matched head versus top-four patch retrieval. Each pair fixes the encoder, names and training patches. SAM~3 supplies the masks unless indicated.}
\begin{tabular*}{\linewidth}{@{\extracolsep{\fill}}lrrrr@{}}
\toprule
Group & Top four & Head & Gain [95\% CI] & Wins\\
\midrule
\multicolumn{5}{@{}l}{\emph{TIPSv2-B/14}}\\
A & 50.92 & 52.73 & $+1.81$ [0.01, 3.43] & 8/10\\
B & 46.82 & 50.75 & $+3.93$ [1.87, 6.18] & 9/10\\
3RScan & 22.86 & 25.32 & $+2.46$ [1.83, 3.07] & 35/39\\
CamVid & 44.46 & 45.35 & $+0.89$ [0.26, 1.52] & 3/4\\
\midrule
\multicolumn{5}{@{}l}{\emph{TIPSv2 with Grounding DINO Tiny and SAM 2.1}}\\
A & 45.01 & 47.57 & $+2.56$ [0.82, 4.16] & 9/10\\
CamVid & 43.61 & 44.02 & $+0.41$ [$-0.54$, 1.37] & 2/4\\
\midrule
\multicolumn{5}{@{}l}{\emph{SigLIP SO400M/14}}\\
A & 33.91 & 35.17 & $+1.26$ [$-0.04$, 2.53] & 8/10\\
3RScan & 16.31 & 17.35 & $+1.05$ [0.54, 1.55] & 30/39\\
\midrule
\multicolumn{5}{@{}l}{\emph{CLIP ViT-B/16}}\\
A & 39.68 & 33.85 & $-5.83$ [$-8.00$, $-3.75$] & 0/10\\
3RScan & 15.79 & 13.96 & $-1.83$ [$-2.55$, $-1.18$] & 7/39\\
\bottomrule
\end{tabular*}
\end{evidence}

The matched TIPSv2 head beats top-four retrieval in 17 of the 20 development rooms, 35 of 39 reference sites and three of four videos. On A, B, 3RScan and CamVid, voting among the 16 nearest keys with softmax weights gives 50.21, 46.12, 22.71 and 43.64 with TIPSv2. A per-name log-mean-exp gives 50.40, 46.47, 22.40 and 41.99. Both use inverse temperature 50. Voting inserts one text key for each unsupported name.

\subsection{Can CLIP features reverse the ranking?}
With standard CLIP ViT-B/16, retrieval leads on both datasets. In this exploratory comparison we test two changes to the frozen features, separately and together (Table~\ref{tab:encoder}). Both predictors use the same ten enrollment views, SAM~3 labels, vocabulary, $512\times512$ inputs and $32\times32$ grid.

\textbf{Remove the mean axis.} We normalize the mean of unit features on labeled enrollment patches to obtain $v$. For both predictors we replace each training and return feature $x$ by $x-v(v^\top x)$ and keep text vectors fixed.

\textbf{Use local values.} We replace the final attention mixture with each token's own projected value and retain the residual and MLP.

\begin{evidence}
\captionof{table}{CLIP patch features at fixed supervision. Gain is the matched head minus top-four retrieval per name in mIoU points. Intervals pair rooms or sites. Bold marks the largest mean gain in each group.}
\label{tab:encoder}
\begin{tabular*}{\linewidth}{@{\extracolsep{\fill}}lrrrr@{}}
\toprule
Features & Top four & Head & Gain & 95\% CI\\
\midrule
\multicolumn{5}{@{}l}{\textit{ScanNet A (10 rooms)}}\\
Standard & 39.68 & 33.85 & $-5.83$ & $[-8.00,-3.75]$\\
No mean axis & 41.33 & 37.94 & $-3.39$ & $[-4.31,-2.44]$\\
Local values & 41.26 & 38.42 & $-2.84$ & $[-4.44,-1.40]$\\
Both changes & 42.04 & 42.54 & $\mathbf{+0.50}$ & $[-0.76,2.05]$\\
\midrule
\multicolumn{5}{@{}l}{\textit{3RScan (39 sites)}}\\
Standard & 15.79 & 13.96 & $-1.83$ & $[-2.55,-1.18]$\\
No mean axis & 16.71 & 16.12 & $-0.59$ & $[-1.01,-0.15]$\\
Local values & 16.66 & 16.03 & $-0.64$ & $[-1.28,-0.04]$\\
Both changes & 17.08 & 18.61 & $\mathbf{+1.53}$ & $[1.07,2.00]$\\
\bottomrule
\end{tabular*}
\end{evidence}

On 3RScan, combining the changes raises the head from 13.96 to 18.61 and retrieval from 15.79 to 17.08. The gap shifts by $+3.36$ points [2.51, 4.28]. The joint gap is $+1.53$ [1.07, 2.00] with 33 wins in 39 sites. The joint shift exceeds the sum of the two individual shifts by 0.93 [0.51, 1.37].

On ScanNet A the head wins five of ten rooms, with a gap of $+0.50$ [$-0.76$, 2.05]. These changes isolate two properties within CLIP. The three encoders also differ in pretraining, input resolution and text representation.

\textbf{Can enrollment predict the better method?} We split the ten views by index parity and train on each half to predict teacher labels on the other, keeping the full deployment list. We select the head when it wins on pooled labeled-patch accuracy and retrieval otherwise. On 3RScan this predicts the sign of the return mIoU gap at 31, 30 and 13 of 39 sites for TIPSv2, SigLIP and standard CLIP. Always choosing the better method in each encoder's aggregate comparison would give 35, 30 and 32 correct choices. Agreement with the teacher does not reliably predict the ranking on return.

\subsection{Changing the naming model}
We fixed the retrieval rules and contrasts before segmenting any return frames in 72 additional ScanNet rooms disjoint from A, B and C. We followed the same hash order and sampling protocol. One return scan yielded at most 91 eligible frames, so we took the next eligible room. All predictions were saved before decoding the reference labels.

We ran Qwen2.5-VL-7B-Instruct and Qwen3.8-27B~\cite{qwen38release} separately, using the same instruction, greedy decoding and a 256-token limit. Each produced one response with no parsed names in 720 enrollment images. We kept SAM~3, TIPSv2-B/14, the training recipe and the return frames fixed. We applied the same segmenter to each model's proposals separately. Within each comparison the head and retrieval used the same output list and labeled patches. Restriction to deployed names retained 598,971 of 604,313 patches for 7B and all 540,770 for 27B.

\begin{evidence}
\captionof{table}{Changing the source of category names in 72 ScanNet rooms. Scores are room means over 7,200 return frames. Best per room uses the highest mIoU among the four retrieval rules in that room. Parentheses give wins for the matched head.}
\label{tab:namers72}
\begin{tabular*}{\linewidth}{@{\extracolsep{\fill}}lrr@{}}
\toprule
Readout & 7B & 27B\\
\midrule
Frozen text & 24.76 & 30.35\\
Nearest patch & 52.37 & 54.68\\
Top-four retrieval & 52.82 & 55.27\\
Soft voting & 52.10 & 54.47\\
Log-mean-exp & 50.29 & 53.93\\
Best per room & 53.02 & 55.45\\
Index only & 54.08 & 55.83\\
Text only & 54.04 & 55.69\\
Same-name terms & 53.56 & 55.34\\
Permuted relations & 51.85 & 55.67\\
\midrule
Matched head & \textbf{54.95} & \textbf{56.49}\\
\midrule
\multicolumn{3}{@{}l}{\emph{Head minus control [95\% CI], rooms won out of 72}}\\
Top four & $+2.13$ [1.55, 2.74]\,(62) & $+1.21$ [0.78, 1.64]\,(52)\\
Best per room & $+1.93$ [1.37, 2.52]\,(60) & $+1.03$ [0.60, 1.47]\,(51)\\
Index only & $+0.87$ [0.48, 1.24]\,(54) & $+0.65$ [0.34, 0.97]\,(52)\\
Text only & $+0.91$ [0.51, 1.37]\,(51) & $+0.79$ [0.50, 1.14]\,(58)\\
Same-name terms & $+1.39$ [0.84, 2.02]\,(53) & $+1.15$ [0.74, 1.63]\,(56)\\
\bottomrule
\end{tabular*}
\end{evidence}

The 27B model raises mean mIoU by 1.54 points for the matched head and by 2.45 for top-four retrieval. The difference between their gains is $-0.91$ [$-1.61$, $-0.24$]. We resample 72 rooms in 20,000 paired bootstrap draws. Two-sided tests use 200,000 random sign flips and Holm correction over the ten contrasts in Table~\ref{tab:namers72} and this interaction. The adjusted probabilities are below 0.001 for each head comparison and 0.0112 for the interaction.

We keep 7B as the default for its lower enrollment cost. In a separate timing run on the ten B rooms, the sum of measured enrollment stages averaged 16.51 seconds with 7B and 25.23 with 27B. We timed the naming models on separate RTX PRO 6000 Blackwell GPUs with weights resident. Return inference averaged 19.51 and 19.21 ms per frame on the same ten frames per room. Neither naming model runs on return.

\subsection{Six sources of names on development images}
We also tested the same fitting rule on the ten rooms in A and four CamVid videos. We reused per-image proposals and SAM~3 masks, reconstructing each vocabulary from the ten enrollment images alone. The five local models used BF16. We tested Qwen3-VL-8B-Instruct~\cite{qwen3vlrelease}, Qwen3.5-9B~\cite{qwen35release} and Qwen3-VL-8B-SAMTok~\cite{zhou2026samtok} as separate alternatives to the two models in Table~\ref{tab:namers72}. SAMTok only proposed names. The sixth source used archived Kimi K3 service responses~\cite{kimik3service} from December 2026 (temperature zero, 8,192-token limit). The service weights were unavailable for verification. Empty responses and parse failures contribute no masks and remain in the image budget.

\begin{evidence}
\captionof{table}{Development comparisons using the same deployment names and patches within each row. Gain is matched head minus top-four retrieval. Wins count rooms or source videos. Empty counts images without a parsed name.}
\label{tab:namersdev}
\begin{tabular*}{\linewidth}{@{\extracolsep{\fill}}lrrrrr@{}}
\toprule
Name source & Top four & Head & Gain [95\% CI] & Wins & Empty\\
\midrule
\multicolumn{6}{@{}l}{\emph{ScanNet A, 10 rooms, 100 enrollment images}}\\
Qwen2.5-VL & 50.92 & 52.73 & $+1.81$ [0.02, 3.48] & 8/10 & 0\\
Qwen3-VL & 45.65 & 47.41 & $+1.76$ [0.09, 3.50] & 7/10 & 16\\
Qwen3.5 & 50.68 & 52.70 & $+2.02$ [1.14, 2.94] & 9/10 & 1\\
Qwen3.8 & 52.49 & 53.83 & $+1.35$ [0.33, 2.43] & 8/10 & 0\\
SAMTok & 46.31 & 48.58 & $+2.28$ [0.91, 3.70] & 9/10 & 25\\
Kimi K3 & 54.70 & 56.34 & $+1.64$ [0.35, 2.97] & 8/10 & 1\\
\midrule
\multicolumn{6}{@{}l}{\emph{CamVid, 4 videos, 110 enrollment images}}\\
Qwen2.5-VL & 44.46 & 45.35 & $+0.89$ [0.26, 1.52] & 3/4 & 0\\
Qwen3-VL & 42.01 & 42.89 & $+0.88$ [0.37, 1.32] & 4/4 & 27\\
Qwen3.5 & 43.82 & 43.83 & $+0.01$ [$-1.06$, 1.06] & 2/4 & 6\\
Qwen3.8 & 45.72 & 44.93 & $-0.79$ [$-2.15$, 0.58] & 2/4 & 0\\
SAMTok & 41.57 & 41.14 & $-0.43$ [$-1.11$, 0.72] & 1/4 & 10\\
Kimi K3 & 46.34 & 46.74 & $+0.40$ [$-0.58$, 1.28] & 3/4 & 0\\
\bottomrule
\end{tabular*}
\end{evidence}

The matched head leads on average with all six sources in A. On CamVid, top-four retrieval leads with Qwen3.8 and SAMTok. These descriptive intervals use 20,000 paired bootstrap draws over rooms or videos. The six sources share evaluation images. The 7B row reuses the predictions from Table~S2, which reports intervals from 2,000 draws. With Qwen3.5-9B, training the default head on all names gives 52.71 on A and 43.95 on CamVid.

\section{Visibility and cross-name evidence}
\label{sec:geometry}
\textbf{Three tests of visibility.} A depth hit asks whether an enrollment camera saw the same surface. A mask vote also requires a usable label there. An outside point projects into none of the enrollment views. We compare the head with top-four retrieval on classes shared by hits and outside points to separate visibility from changes in class composition.

\subsection{Reprojecting enrollment masks}
We back-project each valid return depth sample and use the scan alignment to project it into the ten enrollment cameras. A hit requires positive depth, an in-frame projection and agreement within 5\% of the measured enrollment depth. With no hit, a missing in-frame depth makes the comparison unknown. We exclude unknown samples and points outside the return RGB image. A hit casts a vote only if the projected RGB location has a teacher label in the deployment list. We use the original full-resolution mask winners and break vote ties by the earliest list entry.

All 90 rescans have both voting and nonvoting locations. Of 188,439,800 valid samples with evaluable geometry, 43,161,952 receive votes. Coverage averages 23.85\% after averaging within sites and then over sites. Treating abstentions as errors gives direct transfer 9.63 overall. Falling back to frozen text scores raises this to 20.89. Where masks can vote, transfer leads the matched head by 2.55 points [1.12, 3.97]. Elsewhere the head leads top-four retrieval by 3.01 [2.20, 3.83], winning at 36 of 39 sites.

\begin{evidence}
\captionof{table}{3RScan at evaluable depth samples. Each column pools its own counts. Mask transfer falls back to frozen text scores when no view votes.}
\begin{tabular*}{\linewidth}{@{\extracolsep{\fill}}lrrr@{}}
\toprule
Method & Vote & No vote & All\\
\midrule
Names alone & 16.81 & 16.56 & 16.85\\
Mask transfer + text & \textbf{32.43} & 16.56 & 20.89\\
Top-4 patches per name & 28.75 & 21.67 & 23.45\\
SiteScribe, matched & 29.87 & \textbf{24.68} & 26.07\\
Mask transfer + matched head & \textbf{32.43} & \textbf{24.68} & \textbf{26.40}\\
\bottomrule
\end{tabular*}
\end{evidence}

Using the matched head wherever no view votes gains 0.33 points [$-0.03$, 0.68] over the head alone, with gains at 23 of 39 sites. We recompute IoU from the combined predictions. This diagnostic requires depth, poses and scan alignment at inference.

\subsection{Storing labels by location}
Semantic maps and open-vocabulary scene graphs store evidence by location~\cite{huang2023vlmaps,gu2024conceptgraphs,werby2024hovsg}. We back-project the ten enrollment masks into the reference scan and store a majority label per occupied voxel. Each voxel has a unique integer coordinate triple. On return we query the cell containing the aligned depth point. Empty cells fall back to the same frozen text scores as mask transfer. We vary cell width around 4\,cm using exactly the evaluable samples above. Larger cells return more labels, including some just beyond the camera frusta. At 8\,cm the map covers 2.25\% of outside samples, compared with 0.60\% at 4\,cm.

\begin{evidence}
\captionof{table}{Geometric label memory over 39 sites. Coverage is the fraction with a label before fallback. Differences compare each map with mask transfer using the same fallback.}
\begin{tabular*}{\linewidth}{@{\extracolsep{\fill}}lrrr@{}}
\toprule
Memory & Coverage & mIoU & Difference [95\% CI]\\
\midrule
Mask transfer & 23.85\% & 20.89 & Ref.\\
2\,cm cells & 10.38\% & 18.60 & $-2.29$ [$-3.30$, $-1.61$]\\
4\,cm cells & 18.58\% & 19.87 & $-1.02$ [$-1.41$, $-0.72$]\\
8\,cm cells & 27.07\% & 21.08 & $+0.20$ [$-0.10$, 0.59]\\
\bottomrule
\end{tabular*}
\end{evidence}

\subsection{Frame coverage and point visibility}
Frame coverage is the fraction of geometrically evaluable depth samples with a hit, independent of teacher labels. We sort within each rescan, breaking ties by frame index. The first and last 33 frames define the low and high groups. One frame has no evaluable depth samples and enters only the full-window comparison.

\begin{evidence}
\captionof{table}{Geometry without requiring a teacher vote. Each pair of rows averages IoU over classes present on both sides within each rescan. False positives on other classes still count.}
\begin{tabular*}{\linewidth}{@{\extracolsep{\fill}}lrrr@{}}
\toprule
Subset & Top four & Head & Gain [95\% CI]\\
\midrule
Low coverage & 20.56 & 23.63 & $+3.08$ [2.20, 3.94]\\
High coverage & 24.93 & 26.91 & $+1.98$ [1.29, 2.67]\\
\midrule
No depth hit & 23.42 & 26.57 & $+3.15$ [2.36, 3.96]\\
Depth hit & 26.23 & 27.72 & $+1.49$ [0.75, 2.31]\\
\bottomrule
\end{tabular*}
\end{evidence}

The paired class restriction retains 6.77 classes on average for whole frames and 7.13 for the depth subsets. The low-minus-high gain is 1.10 points [0.20, 2.03] with common classes. A missing hit can reflect occlusion, motion or registration error.

\begin{evidence}
\captionof{table}{Whole frames grouped within rescans. We include all classes present in each group and pool full-resolution counts. Gain compares the matched head with top-four retrieval.}
\begin{tabular*}{\linewidth}{@{\extracolsep{\fill}}lrrrr@{}}
\toprule
Mean coverage & Names & Top four & Head & Gain\\
\midrule
Low (6.56\%) & 14.97 & 20.05 & 22.98 & $+2.93$\\
Middle (26.22\%) & 15.40 & 21.57 & 23.62 & $+2.06$\\
High (60.18\%) & 15.96 & 24.64 & 26.63 & $+1.99$\\
\bottomrule
\end{tabular*}
\end{evidence}

\subsection{Points without geometric support}
To check sensitivity to the depth test, we hold predictions fixed and vary the relative tolerance. The hit rate pools labeled, geometrically evaluable samples per rescan before averaging by site. For each tolerance we recompute the classes common to both regions. We use the same 90 rescans at each tolerance.

\begin{evidence}
\captionof{table}{Matched head minus top-four retrieval. The last column pairs the two gains within each site.}
\begin{tabular*}{\linewidth}{@{\extracolsep{\fill}}rrrrr@{}}
\toprule
Tolerance & Hit rate & Hit & Miss & Miss minus hit [95\% CI]\\
\midrule
1\% & 13.08\% & $+1.43$ & $+2.73$ & $+1.30$ [0.34, 2.26]\\
2\% & 21.07\% & $+1.46$ & $+2.87$ & $+1.41$ [0.48, 2.33]\\
5\% & 31.79\% & $+1.49$ & $+3.15$ & $+1.66$ [0.76, 2.57]\\
10\% & 36.73\% & $+1.47$ & $+3.32$ & $+1.85$ [0.92, 2.80]\\
\bottomrule
\end{tabular*}
\end{evidence}

At 5\%, the miss-minus-hit difference in gains is positive at 30 of 39 sites. The mean difference stays positive over the tested tolerances from 1\% to 10\%.

At 5\%, we exclude 64.83 million labeled samples with invalid return depth and 27.73 million with unknown enrollment support. Of the remaining 188.44 million, 56.92 million have a hit. We split the rest by projection into the ten RGB and depth cameras. Outside means no projection into either sensor in any view. RGB only means a projection into an RGB image but no depth image. For points inside a depth image, consistently nearer enrollment measurements are compatible with occlusion. Other discrepancies form the last group. These groups describe surfaces. An object with a surface outside the views may have another surface inside them.

\begin{evidence}
\captionof{table}{Disjoint regions at 5\%. Each row uses its own present classes and includes all 39 sites. Counts are pooled in millions. Gains use unrounded scores.}
\begin{tabular*}{\linewidth}{@{\extracolsep{\fill}}lrrrrr@{}}
\toprule
Region & Count & Names & Top four & Head & Gain\\
\midrule
Depth hit & 56.92 & 16.53 & 26.16 & 27.65 & $+1.49$\\
\midrule
Outside & 100.97 & 15.87 & 20.75 & 24.20 & $+3.44$\\
RGB only & 0.29 & 17.04 & 22.53 & 26.96 & $+4.43$\\
Nearer & 19.86 & 15.27 & 21.46 & 23.32 & $+1.86$\\
Other & 10.38 & 14.03 & 18.81 & 20.90 & $+2.09$\\
\bottomrule
\end{tabular*}
\end{evidence}

Outside all views, top-four retrieval gains 4.89 [2.25, 7.97] over names alone. The head gains 8.33 [5.52, 11.71] over names (34/39 wins) and 3.44 [2.48, 4.49] over retrieval (36/39). Fig.~1 uses the rescan nearest the three outside means in Euclidean distance, then the frame nearest its pooled outside fraction (58.16\% on this frame). We require half the grid evaluable and at least 10\% of known points on each side. We pair the dominant outside name with its largest teacher mask, excluding walls, floors and names without masks. The teacher mask and the return prediction may depict different cabinets.

\subsection{Does the gap persist for the same classes?}
The 3.44-point gain includes every class present outside. To compare regions, we restrict each of the 90 rescans to classes present both outside all ten views and at depth hits under the 5\% tolerance. We retain all false positives. The matched head gains 3.48 mIoU points over top-four retrieval outside and 1.60 at hits. The paired difference is 1.88 [0.79, 3.00], positive at 29 of 39 sites.

\textbf{Matching visual similarity within a class.} This additional comparison measures class-averaged accuracy in percentage points.
To control for appearance, we reuse the same predictions and compute each return patch's largest cosine similarity to a stored visual key. We exclude fallback text keys and bilinearly interpolate the similarity field to evaluation points. Within each rescan, we group points by ground-truth class and similarity in bins of width 0.02 starting at $-1$.

For a class and bin with $h$ hits and $o$ outside points, each region contributes weight $\min(h,o)$. We average the two methods' accuracy differences over bins with these weights, then equally over classes with positive total weight. This retains 6.92 classes per rescan on average. We average rescans within a site and resample the 39 sites in 20,000 paired bootstrap draws.

In this matched comparison, the compiled head gains 3.19 points outside and 2.04 at hits. The paired difference is 1.16 [0.20, 2.16], positive at 24 of 39 sites. The difference is 1.44 [0.43, 2.48] on the same classes without similarity weighting. Bin widths of 0.01 and 0.05 give weighted differences of 1.18 and 1.17. This weighting balances the nearest-key similarity distribution within each class over bins shared by both regions.

We repeated this diagnostic on the same 90 rescans with names from Qwen3.8-27B. The matched head gains 2.81 mIoU points [1.71, 4.02] over top-four retrieval outside and 1.22 [0.51, 1.94] at depth hits. On common classes, the paired gap is 1.76 [0.82, 2.78]. Matching class and nearest-key similarity gives a gap of 1.13 percentage points in class-averaged accuracy [0.35, 1.92]. This additional analysis resamples the same 39 sites in 20,000 draws.

\subsection{Visual readout and visibility}
The winner can change while the regional contrast stays positive. On shared classes, the two CLIP changes together turn retrieval leads into learning leads in both regions. The outside-minus-match contrast changes by $-0.01$ points [$-1.39$, 1.37].

\begin{evidence}
\captionof{table}{Matched head minus top-four retrieval in 3RScan mIoU points. Each rescan uses classes present in both regions. The contrast subtracts the depth-match gain from the outside gain.}
\begin{tabular*}{\linewidth}{@{\extracolsep{\fill}}lrrr@{}}
\toprule
Readout & Match & Outside & Contrast [95\% CI]\\
\midrule
TIPSv2 & $+1.60$ & $+3.48$ & $+1.88$ [0.82, 3.06]\\
Dense SigLIP & $+1.16$ & $+1.36$ & $+0.19$ [$-0.33$, 0.73]\\
\midrule
CLIP & $-2.36$ & $-1.21$ & $+1.15$ [0.24, 2.14]\\
Remove direction & $-1.13$ & $-0.10$ & $+1.03$ [0.35, 1.75]\\
Local values & $-0.79$ & $-0.27$ & $+0.52$ [$-0.15$, 1.21]\\
Both changes & $+0.88$ & $+2.02$ & $+1.14$ [0.42, 1.95]\\
\bottomrule
\end{tabular*}
\end{evidence}

The six readouts share the same 90 rescans. For the same TIPSv2 contrast of 1.88 points, 2,000 paired bootstrap draws over 39 sites give [0.79, 3.00] in the main analysis. The 20,000 draws used for every row here give [0.82, 3.06]. Intervals include zero for dense SigLIP and CLIP with local values alone.

\subsection{Effects of cross-name relations on scores}
With text rows $T$, we retain only the diagonal of $(TP)(TP)^\top$ in the matched regression score, fixing classification, identity and normalization. The full expansion reproduces at least 99.9995\% of archived labels per rescan with relative score error below $7.5\times10^{-6}$ before normalization.

\begin{evidence}
\captionof{table}{Reassigning relations to names on 90 rescans. Gains compare the original assignment with the permuted one. The lower block restricts both regions to their common classes.}
\begin{tabular*}{\linewidth}{@{\extracolsep{\fill}}lrrrr@{}}
\toprule
Region & Permuted & Original & Gain [95\% CI] & Wins\\
\midrule
Depth hit & 25.48 & 27.65 & 2.17 [1.31, 3.11] & 32/39\\
Miss & 23.22 & 25.00 & 1.78 [0.95, 2.66] & 30/39\\
Outside & 22.46 & 24.20 & 1.74 [0.85, 2.63] & 31/39\\
\midrule
Depth hit & 25.38 & 27.50 & 2.12 [1.27, 3.06] & 31/39\\
Outside & 23.93 & 25.69 & 1.77 [0.85, 2.68] & 30/39\\
\bottomrule
\end{tabular*}
\end{evidence}

Using all classes present in each region, removing off-diagonal terms costs 2.65 points outside and 1.14 at depth hits. Subtracting the unrounded losses within each site and averaging gives 1.50 points [0.72, 2.30] over 2,000 paired site resamples. The loss is larger outside at 28 of 39 sites. All 90 rescans have classes in common across the two regions. On those classes the loss is 2.59 points outside and 1.21 at hits, a difference of 1.38 [0.60, 2.20].

Outside all views, classification alone gains 3.06 points [1.91, 4.30] over top-four retrieval. The classifier alone uses its own feature norm. On the same common classes, the full head gains 0.48 points outside and 1.38 at hits over classification alone. The outside-minus-hit difference is $-0.89$ [$-1.49$, $-0.37$]. These contrasts isolate two different quantities. One measures how a fitted score uses other names. The other measures the change in performance when the classifier operates alone.

Keeping just the diagonal can change rank. To preserve the spectrum we replace $R=(TP)(TP)^\top$ with $\Pi R\Pi^\top$ for one random permutation per site (seed zero), keeping the visual evidence and normalization fixed. This permutation also reassigns diagonal entries. The outside-minus-hit difference in losses is $-0.43$ [$-1.32$, 0.36] and $-0.36$ [$-1.23$, 0.47] on common classes. Intervals resample sites conditional on the chosen permutations.

\section{Segmentation systems and controls}
\label{sec:systems}
\subsection{Prototype and per-image controls}
Each observed view and deployed name supplies one normalized mean of unit features. The prototype baseline substitutes these means for patch keys. Our RNS-style control~\cite{aravanis2026rns} uses teacher masks in place of human annotations. Each query patch retrieves four prototypes. Their union supplies examples for a fresh bias-free classifier. For each retrieved name we normalize the sum of stored prototypes to obtain $v_c$ and train on normalized mixtures $\lambda t_c+(1-\lambda)v_c$ for $\lambda\in\{0.9,0.8,0.6,0.4,0.2,0\}$.

A softmax over mean query feature and text dot products weights the classes. For unsupported names, text assignments supply a query-specific mean and fused examples receive soft targets. Both temperatures are 0.1. Visual, fused and soft-target losses have weights 1, 1.5 and 0.2. The classifier starts from zero and takes 700 full-batch Adam updates at 0.02 per image. We upsample its class probabilities.

\textbf{Patch classifiers.} We adapt two few-shot classifiers to the same labeled TIPSv2 patches as the matched head. Tip-Adapter~\cite{zhang2022tip} sums $\exp[\beta(\cos(x,k)-1)]$ over all keys $k$ for a name. GDA~\cite{wang2024gda} fits class means and a shared regularized covariance with equal class priors. Both add their scores with weight $\alpha$ to 100 times the text cosine. Unsupported names retain only the text score. We fit on eight enrollment views and select by mean recall over names present in the last two, using their teacher labels. We try $\alpha=10^j$ for integers $-4\leq j\leq2$ and $\beta\in\{2,5,10,20,50\}$ for Tip-Adapter. We refit on all ten views and interpolate scores before assigning names. On CamVid the matched head beats GDA in two of four videos, with a mean difference of 0.11 points [$-1.41$, 1.79] over 20,000 paired video resamples.

Extending the Tip-Adapter grid to include $\alpha=10^3$ and $10^4$ raises mIoU from 46.83 to 48.91 on A and from 42.12 to 43.09 on CamVid. Two of ten rooms and four of eleven road blocks select the new upper limit. We use the common grid for all four datasets in the main comparison.

\textbf{Compact GDA readout.} The text and discriminant scores combine into one affine map on unit patches. Each name costs 768 FP32 weights and one bias. Including the name list, the mean payload is 157.35 KiB on A and 80.66 KiB on CamVid. Online GDA scores 49.19 and 45.24 mIoU at 17.54 and 13.49 ms per frame, respectively. We use the same timed frames as the system comparison in a separate run.

\subsection{Training location and vocabulary}
Local and other-room training use the same 100 ScanNet A images once each. Each other-room fit draws one image from each of nine rooms and another from the next room in cyclic order. With the target room's output list fixed, the local gain averages 9.82 points [5.86, 14.62] (Fig.~\ref{fig:local}). To control training composition, we retain deployed names with support in both allocations and sample each name without replacement down to the smaller count. This leaves 11.7 names per room on average and 36,210 patches per allocation. Local training improves nine rooms and scores 44.48 versus 38.37, a gain of 6.11 [2.37, 10.93]. Using all 90 other-room views without matching gives 48.99.

Redistributing the 100 images across rooms gives 42.97. One shared head trained on all 100 images with room-specific readouts reaches 53.17. In a separate swap on ten return frames per A room, we fix the list length at 40 and average over nine donor rooms. The local head and list score 52.26. Swapping just the head gives 38.51, swapping just the list gives 37.23 and swapping both from one donor gives 28.88. With a head trained jointly on all ten rooms, local lists of length 40 give 53.13 versus 49.83 for a global list of length 40. The local list improves on the global list in four of ten rooms. The full 263-name union gives 53.51.

\begin{evidence}
\includegraphics[width=\linewidth]{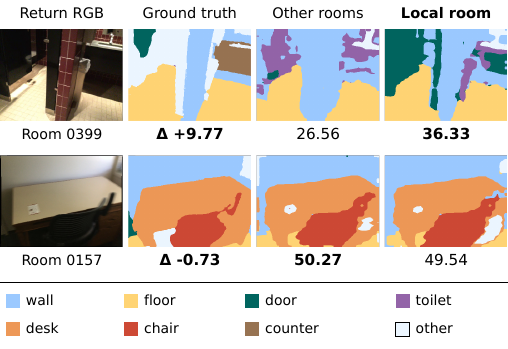}
\captionof{figure}{Changing the source of training images with the output list fixed. We show the room nearest the mean gain and the sole reversal. Numbers pool 100 frames per room. Each example minimizes the distance between its two frame scores and the room scores.}
\label{fig:local}
\end{evidence}

\subsection{Comparing segmenters}
All eight entries in Table~4 use the same ordered site list. Figure~3 shows four of them~\cite{wang2024sclip,shin2024pixelclip,cho2024catseg}. ProxyCLIP~\cite{lan2024proxyclip} and Trident~\cite{shi2025trident} pair CLIP ViT-B/16 with DINO ViT-B/8 and ViT-B/16, respectively. We resize the short side to 336 and 448 pixels, respectively, with a long-side limit of 2,048 pixels. Trident uses SAM ViT-B for mask refinement on return. Both methods encode site names with their original prompt templates. In the benchmark-name comparison (Table~\ref{tab:external}), benchmark names replace the site list and bypass text matching. SiteScribe keeps its visual head fixed across lists.

On the 1,000 return frames of the ten B rooms, CAT-Seg scores 52.85 and SiteScribe 50.75 with identical room lists. With the original CAT-Seg, the SiteScribe advantage is $+4.11$ points [$-0.62$, 8.55] in A (eight wins) and $-2.10$ [$-7.95$, 3.53] in B (four wins). When both heads train on the same masks, SiteScribe beats fine-tuned CAT-Seg by 4.98 points [1.39, 8.02] on A, winning in nine of ten rooms.

For local fine-tuning, we freeze CAT-Seg's CLIP encoder and update the segmentation head on the ten teacher masks using its native binary cross-entropy loss. Unlabeled positions have all-zero targets. We use the full discovered name set for training, AdamW at $10^{-4}$ for 200 updates with four images per update, and sliding windows at inference. A separate control fits our head on $24\times24$ CLIP patch features from a single pass through the same backbone. The default head leads this variant by 5.00 points [2.82, 7.28] on A and 1.49 [$-0.24$, 3.89] on CamVid. The CLIP variant changes both the features and the input grid.

\begin{evidence}
\captionof{table}{Additional segmenters and vocabulary controls. Views counts images used to prepare each site's list or predictor before return.}
\label{tab:external}
\begin{tabular*}{\linewidth}{@{\extracolsep{\fill}}lrrr@{}}
\toprule
Predictor & Views & A & CamVid\\
\midrule
VFSS~\cite{reichard2025vocabfree}, per-frame RAM~\cite{zhang2024ram} & 0 & 35.43 & 23.26\\
CAT-Seg, pooled RAM & 10 & 38.14 & 28.74\\
Frozen TIPSv2, site names & 10 & 21.00 & 13.15\\
\midrule
\multicolumn{4}{@{}l}{\emph{Benchmark names at inference}}\\
NACLIP & 0 & 35.11 & 28.92\\
ProxyCLIP & 0 & 38.07 & 34.61\\
Trident & 0 & 39.55 & 34.69\\
SCLIP & 0 & 31.66 & 27.65\\
PixelCLIP & 0 & 34.08 & 34.48\\
CAT-Seg & 0 & 53.67 & \textbf{54.15}\\
SiteScribe & 10 & \textbf{56.11} & 41.73\\
\bottomrule
\end{tabular*}
\end{evidence}

Both RAM controls use the same Swin-L tagger and CAT-Seg weights trained on COCO-Stuff masks. Pooling counts each string once per image with the Qwen ranking and caps.

\textbf{AutoSeg reproducibility.} Repeated interpolation changed AutoSeg predictions on identical inputs, preventing a stable ranking. Its score on ten evenly spaced return frames per A room was 15.01 versus 3.77 on the full window in the same process.

\subsection{Using masks as visual prompts}
In-context segmenters turn a labeled example into a prompt~\cite{wang2023seggpt,zhang2023persam,qi2026dcsam}. For each name we prompt SegGPT (ViT-L) with the enrollment image containing its largest teacher mask. This supplies examples for 307 of 522 room--name pairs in A. Only names with a visual prompt compete in each room. We run each binary prompt independently in mixed BF16 precision. We score each pixel by negative squared RGB distance to the white foreground color and bilinearly upsample the scores before choosing a name. On the same 1,000 return images, SegGPT scores 38.95 and SiteScribe 52.79. The paired gain is 13.84 points [9.62, 18.34] across ten rooms, positive in all ten.

\subsection{KITTI-STEP road sequences}
KITTI-STEP~\cite{weber2021step} contributes nine validation sequences. Each sequence enrolls ten frames and returns thirty frames from its earliest contiguous block of fifty, with discovery, teacher masks, features and training unchanged from the main configuration. Deployment lists retain the 22 most frequently proposed names per sequence. We score semantics over the nineteen Cityscapes evaluation classes with the same text mapper, each sequence weighted equally. CAT-Seg runs its official sliding-window inference with each site's list.

\begin{evidence}
\captionof{table}{KITTI-STEP validation sequences (9, equal weight). All methods share the site names. Differences are paired over sequences.}
\label{tab:kittistep}
\begin{tabular*}{\linewidth}{@{\extracolsep{\fill}}lrr@{}}
\toprule
Method & mIoU$\uparrow$ & $\Delta$ vs.\ nearest [95\% CI]\\
\midrule
Names alone (frozen) & 7.62 & $-24.09$ [$-27.68$, $-20.62$]\\
Nearest patch cache & 31.71 & Ref.\\
Matched head & 32.89 & $+1.18$ [0.16, 2.25]\\
\midrule
SiteScribe, default & 32.91 & $+1.20$ [0.18, 2.30]\\
CAT-Seg (zero-shot) & \textbf{33.88} & $+2.16$ [$-0.04$, 4.73]\\
\bottomrule
\end{tabular*}
\end{evidence}

Across nine sequences, the mean difference between SiteScribe and CAT-Seg is $-0.96$ points [$-2.88$, 0.66]. We also hold the compiled head fixed and edit only the deployment list. Replacing names lowers accuracy, while the interval for adding synonyms includes zero (Table~\ref{tab:listedit}).

\begin{evidence}
\captionof{table}{Deployment-list edits on KITTI-STEP with the compiled head held fixed. The perturbed readout replaces or adds text rows only.}
\label{tab:listedit}
\begin{tabular*}{\linewidth}{@{\extracolsep{\fill}}lrr@{}}
\toprule
Deployment list & mIoU$\uparrow$ & $\Delta$ [95\% CI]\\
\midrule
Original (22 names) & 32.91 & Ref.\\
Synonym substitutions & 28.44 & $-4.48$ [$-5.54$, $-3.46$]\\
Hypernym substitutions & 28.75 & $-4.16$ [$-5.51$, $-2.70$]\\
Drop every fourth name & 27.41 & $-5.50$ [$-7.66$, $-3.53$]\\
\midrule
Add synonyms alongside & \textbf{32.99} & $+0.07$ [$-0.10$, 0.29]\\
\bottomrule
\end{tabular*}
\end{evidence}

\subsection{Accuracy at high confidence}
We rank valid pixels separately for each readout and room on the 100 return frames of each ScanNet A room. Confidence is the maximum softmax probability over deployment names. We give tied pixels at the cutoff equal fractional weights so the selected group accounts for exactly 10\% of valid pixels. A boundary pixel has another valid class in a square neighborhood of radius 1\% of the image diagonal, rounded down. Ignored pixels do not define boundaries.

Top-group accuracy rises in all ten rooms, by 32.4 percentage points on average [18.9, 49.8]. Within the boundary band the gain is 42.4 points [27.7, 57.0] (Table~\ref{tab:truthful}). We also compute expected calibration error (ECE)~\cite{guo2017calibration} over all valid pixels. We use ten confidence quantile bins per room and put ties at a bin boundary in the higher bin. Mean ECE changes by $-0.071$ [$-0.173$, 0.016].

\begin{evidence}
\captionof{table}{Accuracy in each readout's top 10\% by confidence on ScanNet A. ECE uses all valid pixels.}
\label{tab:truthful}
\begin{tabular*}{\linewidth}{@{\extracolsep{\fill}}lrrrr@{}}
\toprule
Readout & Overall$\uparrow$ & In band$\uparrow$ & Interior$\uparrow$ & ECE$\downarrow$\\
\midrule
Frozen & 65.9\% & 38.6\% & 67.9\% & 0.227\\
Compiled & \textbf{98.3\%} & \textbf{80.9\%} & \textbf{98.5\%} & \textbf{0.156}\\
\bottomrule
\end{tabular*}
\end{evidence}

\subsection{Selecting qualitative examples}
For the main comparison figure, we select two A rooms whose SiteScribe minus CAT-Seg gaps are closest to the mean and upper quartile, plus the CamVid block closest to the four-video mean gap. Within each window we choose the valid frame whose four mIoUs are jointly nearest in Euclidean distance to the corresponding window scores. We select these examples after scoring the full evaluation windows (Table~4).

\textbf{Where the two systems differ.} A separate comparison of CAT-Seg and SiteScribe uses valid pixels within 1\% of the image diagonal of another valid class. We replace CAT-Seg predictions with SiteScribe predictions in the band and interior in both orders, averaging marginal changes in full-image mIoU. The band and interior contribute $+0.03$ and $+4.08$ on A, and $-2.68$ and $-2.73$ on CamVid.

\section{Enrollment, storage and training targets}
\label{sec:targets}
\subsection{Enrollment size and the return on additional views}
Table~\ref{tab:views} compares eight to fifteen views on the development sets with an uncapped cache and one nearest patch per name. Table~\ref{tab:sitecap} extends the range to forty views under a common storage limit. At each step we rebuild the vocabulary and give both methods the same labeled patches. The nested views can introduce new names as well as new examples.

\begin{evidence}
\captionof{table}{Return mIoU by enrollment budget. Gain compares the matched head with nearest-patch retrieval per name. The default head uses all training names. Bold marks the largest mean gain and the highest default score in each group.}
\label{tab:views}
\begin{tabular*}{\linewidth}{@{\extracolsep{\fill}}rrrrrr@{}}
\toprule
Views & Nearest & Matched & Gain & Paired 95\% CI & Default\\
\midrule
\multicolumn{6}{@{}l}{\textit{ScanNet A (10 rooms)}}\\
8 & 49.50 & 51.77 & $+2.27$ & $[0.43,3.77]$ & 51.76\\
9 & 48.62 & 50.92 & $+2.31$ & $[0.35,3.76]$ & 51.01\\
10 & 50.40 & 52.73 & $\mathbf{+2.33}$ & $[0.32,4.14]$ & 52.79\\
11 & 50.37 & 52.69 & $+2.32$ & $[0.29,4.29]$ & 52.72\\
12 & 51.61 & 53.53 & $+1.91$ & $[-0.23,4.12]$ & 53.58\\
13 & 51.91 & 53.72 & $+1.82$ & $[-0.28,3.87]$ & \textbf{53.74}\\
14 & 51.72 & 53.04 & $+1.33$ & $[-0.79,3.41]$ & 53.03\\
15 & 51.19 & 52.92 & $+1.72$ & $[-0.34,3.78]$ & 52.89\\
\midrule
\multicolumn{6}{@{}l}{\textit{CamVid (4 source videos)}}\\
8 & 42.99 & 44.95 & $+1.95$ & $[1.44,2.70]$ & 44.93\\
9 & 42.97 & 45.14 & $+2.17$ & $[1.78,2.59]$ & 45.07\\
10 & 43.10 & 45.35 & $\mathbf{+2.26}$ & $[1.78,2.74]$ & 45.26\\
11 & 43.36 & 45.23 & $+1.87$ & $[1.21,2.53]$ & 45.12\\
12 & 43.62 & 45.43 & $+1.81$ & $[1.07,2.55]$ & 45.26\\
13 & 43.31 & 45.29 & $+1.98$ & $[0.68,3.28]$ & 45.10\\
14 & 43.46 & 45.49 & $+2.04$ & $[0.75,3.32]$ & 45.32\\
15 & 43.55 & 45.46 & $+1.92$ & $[0.53,3.30]$ & \textbf{45.33}\\
\bottomrule
\end{tabular*}
\end{evidence}

The mean gain peaks at ten views, with 2.33 points on ScanNet A and 2.26 on CamVid. On A the gains at ten and eleven views differ by just 0.01 points. The intervals include zero at 12 to 15 views on A. The default head reaches its highest absolute mIoU later, at 13 views on A and 15 on CamVid.

\subsection{A common storage limit}
How much can each representation retain as the number of views grows? In each of the ten rooms in A, we rebuild the list of up to 64 names from each nested subset of enrollment images. All methods receive the same labeled patches for those names. We limit each representation to 1.25 MiB per room, counting the UTF-8 list, text vectors, biases and method-specific tensors. We exclude the shared encoder and file headers. The head, capped cache and ridge classifier average 1.095, 1.249 and 0.307 MiB at ten views.

\begin{evidence}
\captionof{table}{Return mIoU in A under a common storage limit. Nearest and Top-4 share the same retained patches. Mean uses one prototype per name.}
\label{tab:sitecap}
\begin{tabular*}{\linewidth}{@{\extracolsep{\fill}}rrrrrrr@{}}
\toprule
Views & Nearest & Top-4 & Mean & Ridge & Linear & Head\\
\midrule
1 & 19.64 & 19.91 & 21.22 & 21.03 & 18.18 & 22.58\\
2 & 25.94 & 25.86 & 27.09 & 27.92 & 23.88 & 30.18\\
5 & 38.54 & 39.30 & 37.07 & 41.88 & 36.37 & 43.51\\
10 & 46.16 & 46.53 & 47.76 & 51.39 & 46.57 & 52.73\\
20 & 47.05 & 47.55 & 47.36 & 52.81 & 48.13 & 53.26\\
40 & 45.99 & 45.51 & 46.04 & 52.21 & 46.82 & 53.60\\
\bottomrule
\end{tabular*}
\end{evidence}

We store FP32 vectors with one byte per patch label. A random permutation supplies one patch per represented name first, then fills the remaining space in order. At ten views this retains 362--386 of 6,811--9,255 patches per room. Top-4 averages up to four neighbors per name. The mean prototype normalizes the sum of unit features. These three rules use text for unsupported names. The two classifiers mask unsupported rows and use unit features. Ridge fits one-hot targets with penalty $m/d$. The bias-free linear classifier starts at zero and takes 80 full-batch AdamW steps on cross-entropy at learning rate $0.001$ and weight decay $0.0001$. We use seed 0. The matched head uses 80 epochs with batches of up to 32 views, giving 160 updates at 40 views and 80 elsewhere.

At 40 views, even selecting the best of nearest, Top-4 and mean by return mIoU in each room leaves a gap of 4.33 points [1.83, 6.87] in favor of the head (Table~\ref{tab:sitecap}). Intervals use 20,000 paired room resamples. The list changes with the views, and the cap affects the cache more than the head. Ridge comes within half a point at 20 views.

\textbf{Which examples should a small cache keep?} Table~\ref{tab:compact} compares three ways of using the same ten views. View coverage reserves one patch per supported name, then cycles through nonempty name--view pairs in random order, drawing one unused patch from each. The readout averages up to four neighbors per name. For multiple prototypes, we reserve one center per supported name and distribute the remaining centers in proportion to the remaining patch counts. We initialize from randomly selected patches, run six spherical $k$-means updates per name and take the maximum cosine. Both rules use text for unsupported names.

\begin{evidence}
\captionof{table}{Return mIoU under a 1.25 MiB limit per site. The matched head and all alternatives receive the same labeled patches. Sizes are mean logical payloads in MiB.}
\label{tab:compact}
\begin{tabular*}{\linewidth}{@{\extracolsep{\fill}}lrrrr@{}}
\toprule
& \multicolumn{2}{c}{ScanNet A} & \multicolumn{2}{c}{3RScan}\\
\cmidrule(lr){2-3}\cmidrule(l){4-5}
Representation & Size & mIoU & Size & mIoU\\
\midrule
View coverage & 1.249 & 46.84 & 1.249 & 22.60\\
Multiple prototypes & 1.249 & 49.88 & 1.249 & 22.68\\
Prototype + text & 0.307 & 46.75 & 0.333 & 24.16\\
Ridge & 0.307 & 51.39 & 0.333 & 22.90\\
Matched head & 1.095 & 52.73 & 1.107 & 25.32\\
\bottomrule
\end{tabular*}
\end{evidence}

The blend scores each name by a weighted average of the class mean and text cosines. We choose the visual weight from $0,0.25,0.5,0.75,1$ by holding out each enrollment view in turn and maximizing pooled agreement with teacher labels. Ties favor larger visual weights. We rebuild the prototypes from all ten views. This control uses the same TIPSv2 features and teacher as the head. TPA~\cite{wang2026tpa} instead builds DINO prototypes from confident host predictions.

At 1.25 MiB per site on A, the head's lead falls from 6.20 points [3.54, 9.22] over a random top-four cache to 2.85 [0.79, 4.66] over multiple prototypes per name. At 0.5 MiB, the head exceeds the limit and multiple prototypes score 49.43. At 2.5 MiB they score 50.22. On 3RScan, the head beats multiple prototypes at 35 of 39 sites and the blend at 20, with a mean lead of 1.16 points [$-0.21$, 2.68] over the blend. For classes common to both visibility regions, its lead over multiple prototypes grows from 1.98 points at depth matches to 3.59 outside. Against the blend the corresponding leads are 1.66 and 0.59, a change of $-1.07$ [$-2.45$, 0.29]. These comparisons use 20,000 paired room or site resamples.

\subsection{Holding the training examples fixed}
For each eligible name, two independent fits receive one view each or complementary half-samples from both views. Together the fits see identical patches. We average their separate return scores. Mixing views within each fit improves the full head in 18 of 20 development rooms and all four videos.

Removing cross-name terms lowers mean mIoU by 1.52 points over the 20 development rooms and 1.26 on CamVid. The relation controls keep the trained model and feature norms fixed. For text rows $T$, the projected relations are $R=(TP)(TP)^\top$. Keeping only the diagonal removes explicit cross-name terms and can increase the rank. A second control permutes projected directions and restores each original length, preserving the diagonal and subspace dimension. The unmodified expansion reproduces at least 99.9996\% of exported pixel labels in every development room and road block.

\begin{evidence}
\captionof{table}{The first pair uses complementary allocations. The remaining controls use the full training windows.}
\begin{tabular*}{\linewidth}{@{\extracolsep{\fill}}lrrr@{}}
\toprule
Control & A & B & CamVid\\
\midrule
Separate views & 45.41 & 41.41 & 42.04\\
Mixed views & 49.90 & 45.02 & 43.59\\
\midrule
Joint loss & 51.27 & 49.61 & 43.56\\
Shuffled training targets & 48.27 & 43.37 & 34.54\\
Same-name terms & 51.66 & 48.83 & 44.00\\
Reassigned relations & 51.13 & 49.08 & 43.92\\
SiteScribe & 52.79 & 50.75 & 45.26\\
\bottomrule
\end{tabular*}
\end{evidence}

\begin{figure*}[t]
\centering
\includegraphics[width=.98\textwidth]{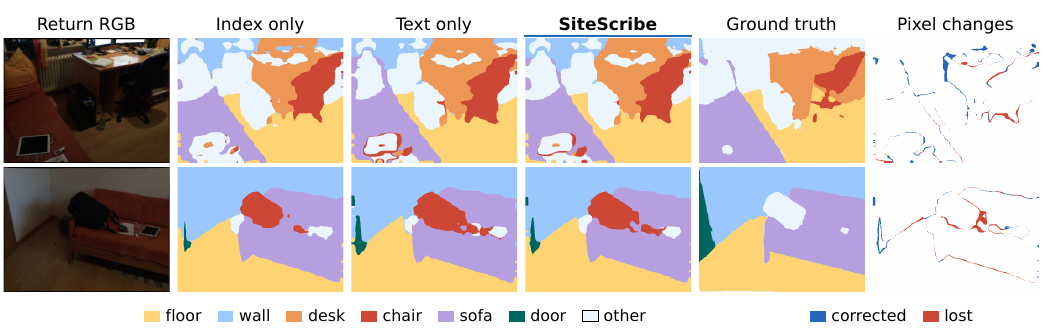}
\caption{Which decisions change when the text target is added. All three heads use the same vocabulary on the first and last return frames of the first B room. The last column marks classifier errors corrected by the folded head in blue and new errors in coral. Pale blue groups other labels.}
\label{fig:branches}
\end{figure*}

\subsection{Separate fits and matched classifier width}
The shared width-160 head minimizes cross-entropy plus 0.1 times cosine distance to the target text vector. We selected the weight on A and CamVid before testing B and kept it for 3RScan. With the same training patches, full training vocabulary and 80 optimizer steps, the shared head scores 24.22 on 3RScan. Separate fitting with the additional closed-form regression gives 25.45, a gain of 1.23 [0.75, 1.73] across 39 sites with 33 wins.

The matched-width control keeps the first classifier and replaces regression with a second classifier of the same inner width as the regression fit. Figure~\ref{fig:branches} instead compares the single targets and the fold. A single width-160 classifier scores 51.27, 49.64, 53.43 and 43.55 on A, B, C and CamVid. A spatial residual with four dilated convolutional blocks scores 49.87, 49.97, 52.76 and 42.79.

\begin{evidence}
\captionof{table}{SiteScribe minus two classifiers at matched width. Wins count rooms, sites or videos with positive differences.}
\begin{tabular*}{\linewidth}{@{\extracolsep{\fill}}lrrr@{}}
\toprule
Group & Mean gain & 95\% CI & Wins\\
\midrule
ScanNet A & $+1.58$ & $[-0.06,\,3.35]$ & 8/10\\
ScanNet B & $+0.82$ & $[-0.98,\,2.37]$ & 8/10\\
ScanNet C & $+0.53$ & $[-0.27,\,1.30]$ & 21/30\\
3RScan & $+0.88$ & $[0.37,\,1.39]$ & 28/39\\
CamVid & $+1.83$ & $[0.29,\,3.39]$ & 3/4\\
\bottomrule
\end{tabular*}
\end{evidence}

\subsection{Text embeddings and soft predictions}
We compare text regression with matching the frozen encoder's distribution over training names. For each labeled patch we minimize $D_{\rm KL}(p_{\rm frozen}\Vert p_{\rm student})$ at the original logit scale. The split control replaces the regression branch with a width-32 residual map fitted by this loss, retaining the width-128 index classifier and the 0.8/0.2 mixture. The original head leads this control by 1.51 points [$-0.42$, 3.67] on A and 2.00 [0.73, 3.34] on CamVid. Separate controls add the same KL term with unit weight to the index loss, either in one width-160 map or in the original classifier with text regression retained. In the latter comparison (Table~3), the change on CamVid is $-2.13$ points [$-3.45$, $-0.09$].

\begin{evidence}
\captionof{table}{Soft targets on identical enrollment features. Widths refer to the residual maps before folding.}
\begin{tabular*}{\linewidth}{@{\extracolsep{\fill}}lrr@{}}
\toprule
Training objectives & A & CamVid\\
\midrule
Index (128) + distribution (32) & 51.28 & 43.26\\
Index and KL jointly (160) & 38.84 & 29.30\\
Index and KL (128) + text (32) & 52.69 & 43.13\\
Index (128) + text (32) & \textbf{52.79} & \textbf{45.26}\\
\bottomrule
\end{tabular*}
\end{evidence}

\subsection{Sharing targets between overlapping masks}
On A and CamVid we replay SAM~3 with the original prompts. Every winning name agrees on the matched training patches. We keep that index for classification and mix text vectors for names within 0.05 of the best mask score, normalizing the result. This affects 8,291 of 83,075 patches on A and 17,953 of 91,528 on CamVid. Weighting by score changes mIoU from 52.73 to 52.83 on A and from 45.35 to 45.25 on CamVid. Uniform weights give 52.83 and 45.25. Randomly reassigning the nonwinning weights among the remaining names gives 52.81 and 45.38. The small gain on A also occurs with random alternatives, and all four videos favor the original single target.

\subsection{Held-out rooms and transfer boundaries}
We prespecified two paired comparisons on C, one against each single target. The joint criterion requires both Holm-adjusted tests to pass at 0.05, both confidence intervals to have positive lower bounds and at least one gain of one point or more. We enumerate all $2^{30}$ paired sign flips using the absolute mean difference and draw 20,000 paired bootstrap samples. The combined head gains 0.73 points over the classifier and 0.64 over the regressor. The adjusted $p$-values are 0.078 and 0.041, respectively. The joint criterion is unmet.

\begin{evidence}
\captionof{table}{SiteScribe minus each head on C. Only the two prespecified comparisons receive adjusted probabilities.}
\begin{tabular*}{\linewidth}{@{\extracolsep{\fill}}lrrr@{}}
\toprule
Reference & Gain [95\% CI] & Wins & Holm $p$\\
\midrule
Classifier & $+0.73$ [$-0.04$, 1.53] & 22/30 & .078\\
Regressor & $+0.64$ [0.15, 1.19] & 21/30 & .041\\
Two classifiers & $+0.53$ [$-0.27$, 1.30] & 21/30 & --\\
Frozen & $+29.58$ [24.86, 34.38] & 30/30 & --\\
\bottomrule
\end{tabular*}
\end{evidence}

A separate prespecified contrast on C compared the gain over classification under stratified sampling and sampling only shared names. The difference was 0.88 [$-0.03$, 1.83], $p=0.0784$.

\textbf{Transfer to unrelated scenes.} With an L/14 backbone and 50 training images per collection, the combined head scores 20.21 on 2,000 COCO-Stuff images~\cite{caesar2018coco} and 14.01 on 1,000 ADE20K images~\cite{zhou2017ade}. Classification alone scores 23.05 and 18.13. These comparisons also change the discovery model and vocabulary size relative to the site protocol.

\subsection{Which target is sensitive to naming errors?}
We restrict supervision to patches labeled with deployment names, as in the matched comparison. This changes the training vocabulary relative to Table~3. Within each development room we randomly select 30\% of these patches, rounding down. Random errors replace each selected label independently with another name drawn uniformly. Consistent errors send all selected patches of a given name to the same alternative using a random cycle over names. Both conditions use the same positions, seed 0 and a fixed output vocabulary. Original labels come from the teacher.

\begin{evidence}
\captionof{table}{Return mIoU in the ten B rooms. The first block compares learning objectives. The second changes which branch receives the altered labels.}
\label{tab:corruption}
\begin{tabular*}{\linewidth}{@{\extracolsep{\fill}}lrrr@{}}
\toprule
Predictor & Original & Random & Consistent\\
\midrule
Classification & 49.78 & 46.66 & 42.97\\
Text regression & 49.81 & 49.21 & 49.09\\
Label smoothing & 47.50 & 44.77 & 40.81\\
Two classifiers & 49.91 & 46.92 & 43.65\\
Scaled residual & 50.11 & 46.09 & 47.30\\
Permuted text rows & 36.56 & 27.39 & 35.02\\
\midrule
Both branches & 50.75 & 50.68 & 50.71\\
Index labels changed & 50.75 & 50.99 & 50.93\\
Text targets changed & 50.75 & 50.53 & 50.59\\
\bottomrule
\end{tabular*}
\end{evidence}

The smoothing weight $0.30K/(K-1)$ for $K$ names matches the expected target under random replacement. The scaled residual uses $0.8G(x)+0.2x$. The permutation shifts regression targets by one row in alphabetical order while keeping the query vectors fixed. We combine independently fitted branches before normalization (Table~\ref{tab:corruption}).

We measure the loss from each predictor's own original score. Compared with classification alone, the head loses 3.80 fewer points under random errors and 9.27 fewer under consistent errors in A. In B these differences are 3.05 [1.47, 4.75] and 6.77 [4.12, 9.13]. Text regression alone also tolerates these errors. Relative to regression the reductions in B are 0.53 [$-0.39$, 1.56] and 0.68 [$-0.44$, 2.08]. Changing only text targets versus only index labels shifts the combined score by $-0.46$ [$-1.03$, 0.06] and $-0.35$ [$-1.14$, 0.30]. Intervals use 20,000 paired room resamples.

\section{Restoring and adding names}
\label{sec:edits}
We distinguish two edits. The first restores two text rows after excluding their exact names from training. The second removes entire name families and adds names using visual prototypes. Its joint budget limits how many trusted enrollment patches can change labels.
\subsection{How the two names are chosen}
Candidates must have four labeled patches in each of at least three enrollment views. We sort by total support, breaking ties alphabetically, and choose the pair from distinct families closest to the median in summed rank distance. Families use the last token and a fixed list of related words such as chair, seat, seating and stool. We remove the selected training and output entries and ignore their winning patches without reassigning overlaps.

\subsection{Restoring only text rows}
We exclude exactly the two selected strings from both fits, retaining other names, and then restore the two unit text vectors with zero bias. The head, feature norms, old scores and non-regression contributions stay fixed. Keeping only same-name terms removes the entire regression contribution for these rows, including any common offset. To preserve the relation values we jointly permute the two columns across supported source names, drawing one permutation without fixed points per unit with seed zero.

For each present target class we credit only pixels won by its restored rows. Old synonyms receive no credit. Three rooms lack a mapped target present on return and remain in overall mIoU. All eleven road blocks qualify. Intervals reflect variation across units at the chosen permutation.

\begin{evidence}
\captionof{table}{Restored-row IoU (\%). The difference compares the original and permuted relations. The indoor mean pools eligible rooms.}
\begin{tabular*}{\linewidth}{@{\extracolsep{\fill}}lrrr@{}}
\toprule
Group & Permuted & Original & Gain [95\% CI]\\
\midrule
A (9 rooms) & 4.71 & 7.28 & $+2.57$ [$-0.92$, 6.62]\\
B (8 rooms) & 0.39 & 2.03 & $+1.64$ [0.23, 3.47]\\
Indoor & 2.68 & 4.81 & $+2.13$ [0.10, 4.45]\\
CamVid & 8.91 & 15.36 & $+6.45$ [3.92, 8.97]\\
\bottomrule
\end{tabular*}
\end{evidence}

Same-name terms alone score zero in each group. Original relations beat permutation in 10 of 17 rooms and all four videos.

\textbf{Scoring at the class level.} Counting all rows mapped to the target class reduces the gains to 0.46 [$-0.44$, 1.43] and 4.64 [2.27, 7.89]. Overall mIoU changes from 42.80 to 42.87 across all 20 rooms and from 39.30 to 40.14 on roads.

\textbf{Classes absent from mapped training names.} Where all training names have recorded mappings and none maps to the target class, original and permuted relations score 0.20 and 0.03 in four rooms and both score zero in two videos.

Replay matches at least 99.9992\% of archived pixel labels per unit. Relative Frobenius error against unnormalized head scores stays below $3.66\times10^{-6}$ overall and $10^{-5}$ on the restored columns.

\subsection{Adding visual prototypes under a joint budget}
We now withhold both entire families. For each proposed name, normalize the average of its mean unit features from the first two qualifying views to obtain $p_c$. We leave $q_c=(t_c+p_c)/2$ unnormalized so disagreement reduces its length. Trusted patches lie outside both pairs of support views and have matching teacher and old predictions.

With $k=\lfloor0.01|\mathcal H|/J\rfloor$, let $d_c^*$ be the $(k+1)$-th largest value of $q_c^\top z-\max_{i\in\mathcal L}\ell_i(z)$ over trusted patches. Set $b_c=\min(0,-d_c^*-10^{-6})$. Ties favor old rows. If $\mathcal H$ is empty we reject all proposals. Otherwise each new row must also win on a teacher-labeled patch of its name in a remaining qualifying view.

\begin{evidence}
\captionof{table}{Return results after family removal. Loss is the percentage of valid pixels changing from correct to incorrect. Triples give A, B and CamVid.}
\begin{tabular*}{\linewidth}{@{\extracolsep{\fill}}lll@{}}
\toprule
Update & Return mIoU & Loss (\%)\\
\midrule
No additions & 39.55 / 41.91 / 35.69 & 0 / 0 / 0\\
Text alone & 41.33 / 42.27 / 38.62 & 0.02 / 0.01 / 0.05\\
Prototype mix & 48.53 / 45.35 / 38.17 & 5.83 / 10.96 / 13.49\\
1\% per row & 51.19 / 49.09 / 43.10 & 1.40 / 3.18 / 2.51\\
1\% joint & 50.82 / 48.69 / 43.93 & 0.99 / 2.27 / 0.98\\
\bottomrule
\end{tabular*}
\end{evidence}

All 31 units meet the joint limit at enrollment. On return, 17 exceed 1\% loss and the maximum is 9.28\%. In a separate ordered split of 15 views, five train the head, five supply proposals and five verify them. The teacher repeats seven of fourteen proposed names and five enter. Scores change from 41.77 to 41.79 on A and remain 43.20 on CamVid. Refitting on all 15 views gives 46.18 and 43.71.

\textbf{Which classes benefit from an edit?} We compare the joint budget with no additions in the 20 development rooms. The two proposed names map to at least one class present on return in 17 rooms. Averaging over distinct target classes within each eligible room and then over rooms, their IoU rises by 34.92 points [23.35, 46.28]. We count all names mapped to each class. This measures recovery after withholding word families, which can leave other names for the same class in training.

For every other present class, adding rows can only shrink its predicted set. Let $T_i$ and $U_i$ denote its true positives and union before ($i=0$) and after ($i=1$) the edit. The change in IoU equals $(T_1-T_0)/U_0 + T_1(1/U_1-1/U_0)$. Across the 20 rooms, lost hits cost 0.94 points and fewer false positives recover 3.53 points in this order of accounting. The net change is $+2.58$ [0.80, 4.90] before rounding. Mean recall across these classes falls in every room, by 1.36 percentage points on average [0.86, 2.05]. These descriptive intervals use 20,000 paired room resamples.

\section{Deployment and configuration choice}
\label{sec:cost}
\subsection{Updating the head on return}
Open-vocabulary segmenters can adapt at inference by minimizing entropy across prompts~\cite{noori2025tta} or retrieving and combining adapters~\cite{qorbani2025semla}. We reset the predictor at the start of each room or road block. Our entropy control~\cite{wang2021tent} takes one Adam step at $10^{-3}$ before predicting each frame. We update either a bias per name and one logit scale, or a rank-eight residual on the compiled features. The first row starts from the text readout without compilation. Our self-training control~\cite{wang2022cotta} adds predictions with probability at least 0.9 and refits both maps after every ten frames using enrollment and past predictions.

\begin{evidence}
\captionof{table}{Return-stream updates. Differences are relative to the fixed compiled head, in mIoU points.}
\begin{tabular*}{\linewidth}{@{\extracolsep{\fill}}lrrrr@{}}
\toprule
Strategy & A & $\Delta$ & CamVid & $\Delta$\\
\midrule
Names + entropy & 20.94 & $-31.85$ & 13.13 & $-32.13$\\
\midrule
Bias and scale & 52.76 & $-0.03$ & 45.25 & $-0.01$\\
Rank-eight update & 34.92 & $-17.87$ & 40.16 & $-5.10$\\
Self-training & 51.56 & $-1.23$ & 43.31 & $-1.95$\\
Fixed head & \textbf{52.79} & Ref. & \textbf{45.26} & Ref.\\
\bottomrule
\end{tabular*}
\end{evidence}

The paired intervals for bias and scale include zero on both datasets. Self-training changes mIoU by $-1.23$ [$-2.64$, 0.14] on A and $-1.95$ [$-2.42$, $-1.47$] on CamVid.

\subsection{Timing the same return frames}
Table~4 uses resident models and site lists. After three warm-ups on the first frame of each window, we time the next ten individually with synchronization from image decoding to CPU labels. Methods share the same 100 frames in A, 900 in 3RScan and 110 in CamVid. We average windows within each room, site or video before weighting these units equally. On A and CamVid, sliding-window CAT-Seg and SiteScribe run separately on the same RTX PRO 6000 Blackwell. Pixel agreement with archived predictions exceeds 99.95\% per window. Accuracy uses all frames. Table~5 measures setup separately on different rooms.

We included 3RScan in Table~4 after observing the advantage over CAT-Seg. On 3RScan, CAT-Seg and its locally tuned variant used one dedicated card. The other original entries used a second card of the same model. We timed ProxyCLIP and Trident separately on dedicated cards of that model, with exact replay on all 1,110 timed frames per method. Single-frame SiteScribe predictions agreed with cached-feature predictions on 99.91\% of pixels overall, but some windows fell below 99.9\%. Scoring all 9,000 frames online changed the mean by less than 0.001 mIoU points. Each method reproduced its own predictions exactly on the 900 timed 3RScan frames.

\subsection{Setup and return time in three rooms}
We time rooms 0424, 0536 and 0411 in B with 64, 64 and 46 names and 50 return frames each. Synchronized batch-one measurements on a shared RTX PRO 6000 Blackwell run from JPEG input to CPU labels after warm-up. We exclude model loading and output files. Enrollment covers ten naming calls, list construction, masks, feature extraction, both fits, folding and table preparation.

Per-frame discovery sums Qwen and SAM~3 times including both JPEG decodes. Top-$K$ ranks names by their 16 highest patch similarities averaged per name before prompting SAM~3. We rotate execution order across frames. For each method we average the three curves $T(n)=T_{\rm enroll}+\sum_{i=1}^{n}t_i$. A sustained crossing requires lower mean time through frame 50. Individual crossings against per-frame discovery are 12, 11 and 10, with a mean-curve crossing at 11. Of the 17.90 s of setup per room, fitting and packing the head account for 0.13 s. Each return frame then takes 20.72 ms on average (Table~5).

\textbf{Full-list comparison.} In a second pass we alternate SiteScribe with SAM~3 prompted by the complete cached list on the same 150 frames. Full-list SAM~3 takes 11.13 s of setup and 1,777.45 ms per frame at 47.09 mIoU. SiteScribe reuses the 17.90 s setup from Table~5 and takes 21.73 ms per frame at 56.66 mIoU. The SiteScribe predictions agree pixel for pixel between passes. SiteScribe has the lower mean cumulative time from frame 4 through frame 50.

\textbf{When compilation pays off.} With setup time $S$ and constant mean frame times $t_{\rm online}>t_{\rm return}$, compilation takes less total time once $n>S/(t_{\rm online}-t_{\rm return})$. The measured means give $17.90/(1.64919-0.02072)\approx10.99$ frames, consistent with the crossing of the measured curves. Here $n$ counts frames across visits that reuse the same head.

Across ten B rooms the compiled head gains 8.00 points over full-list SAM~3, including 5.25 from changes inside masks. On the seven additional rooms the gain is 7.32 points [$-3.52$, 18.52] over 20,000 room resamples. It wins four of the seven rooms against a replication threshold of five.

\begin{evidence}
\captionof{table}{Separate storage comparison on the same 150 images. Files include the vocabulary and metadata but exclude the common encoder. Total seconds include setup and 50 frames.}
\begin{tabular*}{\linewidth}{@{\extracolsep{\fill}}lrrrr@{}}
\toprule
Method & MiB$\downarrow$ & ms/frame$\downarrow$ & Total (s)$\downarrow$ & mIoU$\uparrow$\\
\midrule
FP32 prototypes & 0.409 & 18.53 & 18.66 & 51.63\\
FP32 patch keys & 24.482 & 18.99 & 18.73 & 52.81\\
INT8 patch keys & 6.289 & 19.05 & 18.70 & 52.81\\
RNS-style fit & 0.409 & 127.09 & 24.09 & 44.90\\
FP32 head & 1.115 & 18.67 & 18.78 & 56.66\\
FP16 head & 0.647 & 18.43 & 18.76 & 56.66\\
INT8 head & 0.416 & 18.40 & 18.76 & 56.64\\
\bottomrule
\end{tabular*}
\end{evidence}

We reuse naming and mask times (11.133 and 6.143 seconds) and retime table preparation, feature extraction, fitting, folding, serialization and loading. INT8 uses symmetric scales per output channel and FP32 biases. Timing includes FP32 decoding.

\subsection{Scoring large vocabularies in blocks}
Streaming inference reduces memory use in many-class segmentation~\cite{isensee2026streaming}. We upsample score maps in blocks. Keeping the highest score and index per pixel and updating only on strict improvement preserves the first winner on ties in exact arithmetic. At fixed block width only the low-resolution score tensor grows with the list.

In the first A room we time interpolation and reduction on identical FP32 scores at $1296\times968$, batch one, alternating order after two warm-ups. Blocks of 16 rows match dense NCHW labels on 100 frames (41 names), reducing peak additional memory from 210.6 to 105.3 MiB. Extending to 1,024 names with random unit vectors on ten frames gives 4,934.0 versus 121.7 MiB and 7.16 versus 7.00 ms, again with identical labels. Channels-last changes 19 of 125,452,800 labels at 41 names and one of 12,545,280 at 1,024.

\subsection{One configuration across comparisons}
The default uses ten views, TIPSv2-B/14, a $32\times32$ grid, all discovered training names and seed zero. Projection removes the site mean direction from training and query features. The larger grid uses $48\times48$ patches on both visits.

\begin{evidence}
\captionof{table}{Full-window sensitivity checks. Matched heads use exactly the names and positions of their corresponding caches.}
\begin{tabular*}{\linewidth}{@{\extracolsep{\fill}}lrrrr@{}}
\toprule
Configuration & A & B & 3RScan & CamVid\\
\midrule
Default, seed 0 & 52.79 & 50.75 & 25.45 & 45.26\\
Default, seed 2 & 52.87 & 50.76 & 25.51 & 45.26\\
Projected cache & 50.49 & 46.43 & 22.92 & 43.17\\
Projected matched & 52.84 & 52.26 & 25.36 & 45.39\\
\midrule
Larger grid, cache & 50.91 & 46.74 & 22.10 & 45.29\\
Larger grid, matched & 53.19 & 50.32 & 24.66 & 47.41\\
Larger grid, default & 53.12 & 50.34 & 24.77 & 47.34\\
\bottomrule
\end{tabular*}
\end{evidence}

Seed 1 scored 52.62, 50.65 and 45.20 on A, B and CamVid. On 3RScan we ran seeds 0 and 2 (difference $+0.06$ [$-0.08$, 0.21]). On 3RScan, moving to the larger grid raises mean FP32 key storage from 20.33 to 45.69 MiB per site. In a separate paired run on three B rooms, latency rises from 17.52 to 30.21 ms.

\subsection{When softer targets help}
Uniform smoothing and separate text and visual targets (TV) follow the same pattern. Both improve 3RScan and CamVid scores and reduce accuracy in the 72 additional ScanNet rooms with either naming model (Table~\ref{tab:softsites}). We use the winning mask's name and text vector by default.

\begin{evidence}
\captionof{table}{Return mIoU with different supervision. Full uses all training names. Matched uses only patches labeled with deployment names. D-7B and D-27B use different naming models in the same 72 rooms.}
\label{tab:softsites}
\begin{tabular*}{\linewidth}{@{\extracolsep{\fill}}lrrrr@{}}
\toprule
& \multicolumn{2}{c}{Full} & \multicolumn{2}{c}{Matched}\\
\cmidrule(lr){2-3}\cmidrule(lr){4-5}
Targets & 3RScan & CamVid & D-7B & D-27B\\
\midrule
Original & 25.45 & 45.26 & \textbf{54.95} & \textbf{56.49}\\
Uniform 10\% & 26.18 & 45.56 & 54.76 & 56.18\\
TV & \textbf{26.44} & \textbf{45.66} & 54.61 & 56.09\\
\bottomrule
\end{tabular*}
\end{evidence}

Uniform mixes each one-hot label with 10\% uniform mass over the training names. TV mixes in 20\% soft mass from text for classification and from visual prototypes for regression. For each patch, the two distributions apply a softmax at temperature 0.05 to cosine similarities with text vectors and with normalized per-name sums of unit patches from the other nine views, respectively. The visual distribution excludes names absent from those views. TV keeps both original targets if the winning name lacks such support. The classifier uses cross-entropy and the regressor fits the expected text vector. Both variants keep the same folded head architecture.

On 3RScan, TV gains 0.99 points with the full training vocabulary and 1.06 under matched supervision (25.32 to 26.38). Under matched supervision, mixing 20\% uniform mass into both targets on the same eligible patches gains 1.00 point. In D, TV changes mIoU by $-0.34$ [$-0.55$, $-0.12$] with 7B names and $-0.39$ [$-0.57$, $-0.22$] with 27B names over 20,000 paired room resamples.

False positives account for the drop in D. For each present class, IoU equals the number of true positives divided by the sum of ground-truth and false-positive counts. We replace the original true-positive and false-positive counts with TV's counts in both orders and average each term's contribution. With 7B names, the true-positive term adds 0.07 points while the false-positive term costs 0.41. With 27B names, the corresponding changes are $+0.15$ and $-0.55$ points.

\section{Naming errors and spatial misalignment}
\label{sec:stress}
\subsection{Error patterns on ScanNet B}
\textbf{The pattern of errors matters.} At 50\% replacement, the matched head scores 7.37 mIoU points higher with independent errors than with a consistent substitute for each name (paired 95\% interval [4.28, 10.26]). At 30\%, the two scores differ by only 0.03 points (Table~\ref{tab:stress}).

The teacher chooses both a name and a location for each label. We perturb these choices separately in the ten ScanNet B rooms. Each predictor uses the same ten enrollment views and deployment vocabulary per room. We score the same 100 return frames per room and average rooms equally.

\textbf{Changing the name.} We extend Table~\ref{tab:corruption} to 10\% and 50\% replacement. Within each room we take nested prefixes of one random ordering of patches with deployment names, rounding down. At each rate, the same positions receive either independent random alternatives or a consistent substitute per source name. We reuse the original and 30\% predictions. All fits use seed zero.

\textbf{Changing the location.} On each $32\times32$ grid we discard the rightmost column of labels. We either keep the remaining labels in place or shift them one patch to the right, leaving the first column unlabeled. Both fits see the same number of examples for every name. Only the pairing between labels and visual features changes.

\begin{evidence}
\captionof{table}{Return mIoU on ScanNet B under added label errors. Compare the naming conditions with the original teacher labels and the shift with the cropped grid. Index and Text use one branch each.}
\label{tab:stress}
\begin{tabular*}{\linewidth}{@{\extracolsep{\fill}}lrrr@{}}
\toprule
Enrollment labels & Index & Text & Matched head\\
\midrule
Original teacher & 49.78 & 49.81 & 50.75\\
\midrule
Random 10\% & 47.96 & 49.57 & 50.84\\
Random 30\% & 46.66 & 49.21 & 50.68\\
Random 50\% & 43.94 & 47.70 & 50.16\\
\midrule
Consistent 10\% & 48.08 & 49.46 & 50.64\\
Consistent 30\% & 42.97 & 49.09 & 50.71\\
Consistent 50\% & 33.06 & 42.13 & 42.79\\
\midrule
Cropped grid & 49.39 & 49.55 & 50.41\\
Shifted one patch & 45.99 & 48.89 & 49.20\\
\bottomrule
\end{tabular*}
\end{evidence}

The shift costs classification 3.41 points and the matched head 1.21, a paired difference of 2.19 [1.11, 3.47]. Text regression loses the least (0.66), while the matched head retains the highest mean score. These exploratory intervals use 20,000 paired room resamples of unrounded scores under one perturbation seed.

\subsection{Does naming noise change the visibility advantage?}
The matched head retains a larger lead over retrieval outside the enrollment views under both kinds of naming error (Table~\ref{tab:noisyvisibility}). On 3RScan, we replace 30\% of the labeled patches' names using the two rules from ScanNet B. The head and top-four retrieval receive identical altered labels. We keep the ten enrollment views, deployment vocabulary and visibility regions fixed.

\begin{evidence}
\captionof{table}{Matched head minus top-four retrieval in mIoU points for classes present in both regions of each 3RScan rescan. Difference is outside minus depth match. Brackets give paired 95\% intervals from 20,000 resamples of 39 sites after averaging rescans within sites.}
\label{tab:noisyvisibility}
\begin{tabular*}{\linewidth}{@{\extracolsep{\fill}}lrrr@{}}
\toprule
Labels & Depth match & Outside & Difference\\
\midrule
Original & $+1.60$ & $+3.48$ & $+1.88$ [0.82, 3.06]\\
Random & $+1.94$ & $+4.79$ & $+2.86$ [1.29, 4.62]\\
Consistent & $+4.07$ & $+6.35$ & $+2.29$ [0.95, 3.81]\\
\bottomrule
\end{tabular*}
\end{evidence}

\textbf{What widens the gap.} Consistent substitutions cost retrieval 2.67 points outside. The head changes by $+0.20$ [$-0.59$, 1.01] there and by $-0.57$ at depth matches. Its loss is therefore 0.77 points smaller outside [0.07, 1.51]. All four predictors, including classification and regression alone, show the same direction on average. With random substitutions, the head itself gains 1.33 points [0.25, 2.28] outside. These comparisons use one perturbation seed.

\subsection{Does the gain require random substitutions?}
We can soften the supervision without drawing incorrect names. For $m$ labeled patches and $K$ names, random replacement assigns each patch's original name probability $1-p$ and each alternative $p/(K-1)$, where $p=\lfloor0.3m\rfloor/m$. We train the classifier on this distribution and regress its expected text vector, keeping the query vectors fixed.

On the same 3RScan classes outside all views, softening classification alone gains 0.97 points over hard targets and softening regression alone gains 0.40. Softening both gains 1.59 [0.55, 2.56], exceeding random replacement by 0.26 [0.01, 0.52] across 39 sites. Thus deterministic targets reproduce the direction of the gain. The interaction between the two changes is 0.22 points [$-0.06$, 0.48].
\FloatBarrier
\microtypesetup{expansion=false}
\emergencystretch=2em

\end{document}